\documentclass[review]{elsarticle}
\graphicspath{ {./figures/} }
\usepackage{hyperref}
\usepackage{float}
\usepackage{verbatim} 
\usepackage{apalike}
\usepackage{graphicx}
\usepackage{amsmath,amssymb,amsfonts}
\usepackage{booktabs}
\usepackage{multirow}
\usepackage{subcaption}
\usepackage{xcolor}
\usepackage{textcomp}
\restylefloat{figure}
\floatstyle{plaintop} 
\restylefloat{table}

\newcommand{\gain}[2]{$#1\,_{\scriptscriptstyle\textcolor{green!60!black}{\uparrow #2}}$}
\newcommand{\loss}[2]{$#1\,_{\scriptscriptstyle\textcolor{red}{\downarrow #2}}$}

\journal{Expert Systems with Applications}

\biboptions{authoryear}

\begin{document}
\begin{frontmatter}










\title{Freight-mediated transmission of Strait of Hormuz disruptions to UK energy prices and inflation}

\author[label1]{Thao Pham Phuong\fnref{fn1}}
\ead{thaophgpham684@gmail.com}

\author[label1,label2]{Quang-Anh N. D.\fnref{fn1}}
\ead{q.d.nguyen@mdx.ac.uk}

\author[label1]{Ha Phuong Vu}
\ead{vhpwork1204@gmail.com}

\author[label1,label2]{Huan X. Nguyen\corref{cor1}}
\ead{h.nguyen@mdx.ac.uk}

\cortext[cor1]{Corresponding author.}
\fntext[fn1]{These authors contributed equally to this work.}
\address[label1]{Agora Intelligence Lab, Hanoi 10000, Vietnam}
\address[label2]{London Digital Twin Research Centre, Middlesex University, London NW4 4BT, UK}
\address[label3]{VinUniversity, Hanoi 10000, Vietnam}

\begin{abstract}
The Strait of Hormuz is the world's most critical energy chokepoint, yet how a disruption there transmits to the macroeconomy of a distant importer such as the United Kingdom (UK) remains poorly understood. Combining nonlinear ensemble forecasting, directed acyclic graph causal identification, and structural counterfactual simulation, we trace this transmission through shipping freight, exchange rates, and monetary policy into UK gas prices, inflation, and industrial output. Our central finding is that geopolitical risk does not drive UK gas prices directly: once confounders are controlled, its effect is statistically insignificant, propagating instead through tanker freight costs and market volatility. Freight cost itself matters only beyond a nonlinear threshold, becoming economically material for gas prices solely under severe disruption conditions. We further uncover an asymmetric monetary response, in which freight shocks compress the Bank of England policy rate even as geopolitical stress pushes it upward, and identify two parallel transmission channels dominated by the exchange rate. Escalating closure scenarios imply UK consumer price increases of roughly 0.3 to 1.3 percentage points alongside falling industrial output. These results recast Hormuz risk as a freight-mediated, threshold-dependent vulnerability and offer a transparent framework for monitoring energy resilience.
\end{abstract}


\end{frontmatter}

\section{Introduction}
\label{introduction}
\begin{figure*}[!ht]
    \centering
    \includegraphics[width=0.9\linewidth]{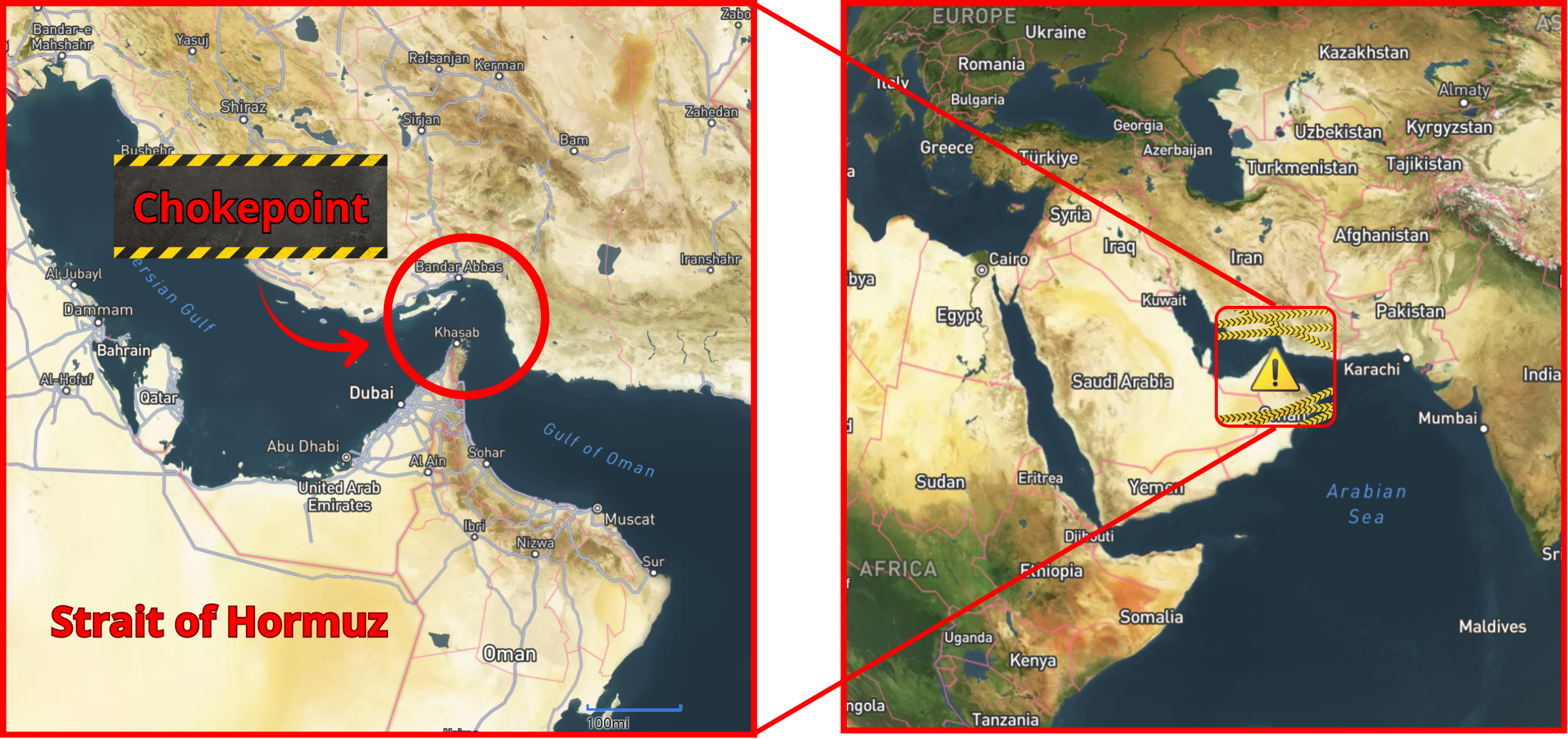}
    \caption{Geographic context of the Strait of Hormuz as a global
    energy chokepoint.}
    \label{fig:hoz}
\end{figure*}

The Strait of Hormuz occupies a uniquely critical position in the global energy system, as illustrated in Figure~\ref{fig:hoz}. Approximately 20 million barrels of oil per day transited the strait in 2024, representing roughly 20\% of global oil demand and more than one-quarter of global seaborne oil trade, alongside close to one-fifth of global LNG shipments, which originate primarily from Qatar \citep{EIA2025hormuz, IEA2026, IMF2026}. The International Monetary Fund estimates that between 25 and 30\% of world oil and 20\% of global LNG supplies depend structurally on uninterrupted passage through the Strait \citep{IMF2026}. The significance of the region extends well beyond its physical role as a logistical bottleneck. While the Strait clearly represents a site of potential supply disruption, it also constitutes a locus of systemic uncertainty, since geopolitical events in the area can alter expectations about future energy accessibility and trigger shocks across global commodity and financial markets \citep{Kilian2009, Caldara2022}.

Following the US-Israel military campaign against Iran launched in February 2026, Iran declared the Strait of Hormuz closed to vessel traffic on 4 March 2026, triggering what the International Energy Agency characterised as the largest supply disruption in the history of the global oil market \citep{IEA2026hormuz}. Brent crude surged past \$100 per barrel within days of the closure, QatarEnergy declared force majeure on all exports, and oil production across Kuwait, Iraq, Saudi Arabia, and the UAE collectively fell by at least 10 million barrels per day as of 12 March \citep{WikipediaFuelCrisis2026}. For Liquefied Natural Gas (LNG) markets, the consequences were especially severe: the closure removed close to 20\% of global LNG supply and drove Dutch Title Transfer Facility (TTF) prices 35\% above pre-war levels by late April, with no alternative routes available to replace Qatari and UAE volumes \citep{IEA2026lng, EIA2026lng, OIES2026hormuz}. Scenario modelling by the \citet{OIES2026hormuz} and analysis in the Oxford Energy Forum \citep{OEF2026} confirmed that Europe, and the UK in particular, faced the most severe medium-term exposure given historically low gas storage of approximately 30\% capacity entering the disruption, with UK inflation expected to breach 5\% \citep{WikipediaEconImpact2026} and chemical and steel manufacturers imposing surcharges of up to 30\% to offset surging energy input costs \citep{WikipediaFuelCrisis2026}.

From this perspective, the geopolitical risk associated with the Strait of Hormuz should be conceptualised not merely as a conventional supply-side disturbance but also as an expectations-driven shock. A perceived rise in the probability of disruption, even absent any actual closure, is sufficient to generate immediate price adjustments \citep{Antonakakis2013}. During episodes of political tension in the Middle East, the Brent crude price has risen by more than 7 to 8 percent within days despite no observable interruption to physical flows. \citet{Kilian2009} attributes such movements to precautionary demand rather than realised output loss, decomposing oil price changes into supply, aggregate demand, and precautionary components, while \citet{Hamilton2009} shows that prices embed a forward-looking fear premium arising from heightened hedging and precautionary storage, a mechanism empirically supported by \citet{AlquistKilian2010} using futures-spread data. Oil prices therefore reflect not only present fundamentals but also the market's forward-looking expectations \citep{Kilian2009, Caldara2022}.

Although roughly 84\% of the oil transiting Hormuz is destined for Asian markets, the consequences of a disruption are not geographically bounded \citep{EIA2025hormuz}. Because oil trades in a unified global market, a shock originating in the Strait reprices the international barrel for all importers, including European buyers with limited direct exposure to Gulf crude. \citet{Fattouh2026} argue that Europe cannot insulate itself from a Hormuz disruption given its limited strategic inventories and intense competition on the spot market, a vulnerability compounded by inadequate bypass infrastructure: the Petroline and Abu Dhabi Crude Oil pipelines together offer only about 2.6 million barrels per day against normal flows of 20 million \citep{EIA2025hormuz}. The chokepoint also propagates through shipping markets, where the Baltic Dirty Tanker Index (BDTI) responds to Gulf geopolitical risk and the oil-to-freight relationship is time-varying, intensifying during periods of elevated uncertainty \citep{PouliasisBentsos2023}. For European gas this matters directly, since LNG delivered to hubs such as TTF or the National Balancing Point is priced to include freight, regasification, and network-access charges, so any increase in shipping distances or vessel scarcity feeds straight into delivered gas prices \citep{OIES2018}. Historically, Hormuz-linked disruptions roughly double oil-price volatility and can generate shortfalls large enough to constitute global energy supply shocks \citep{WorldBank2026}.

These dynamics carry particular significance for the United Kingdom (UK). \citet{Hamilton1983} linked seven of eight post-war US recessions to crude price spikes following Middle East disruptions, including the 1973 embargo, the 1979 Iranian revolution, and the 1990 Gulf War, establishing that Gulf supply shocks transmit rapidly into importing economies, while \citet{Caldara2022} show that geopolitical-risk spikes coincide with declining activity, rising oil prices, and elevated volatility. This pass-through is nonlinear and asymmetric: the \citet{WorldBank2026} estimates that a one percent geopolitically driven supply decline generates an approximately 11.5\% price increase, roughly twice the normal-shock response, a pattern corroborated by structural-VAR evidence that supply shocks raise prices more than they lower output \citep{VerduzcoZanetti2026}, by DSGE analysis showing that even a perceived rise in disruption probability persistently elevates oil-price uncertainty \citep{KilianPlante2024}, and by documented asymmetric pass-through from crude to gasoline and natural gas prices \citep{Atil2014}. Having returned to net oil importer status from the mid-2000s onward as North Sea output declined \citep{HMGovernment2022}, the UK is increasingly exposed to such shocks, which transmit into domestic inflation and financial conditions even before any physical disruption materialises. \citet{MillardShakir2013} find that a ten percent oil supply shock lowers UK GDP by about 0.12\%, with larger effects after the import transition; \citet{Abubakar2024} and \citet{Casoli2024} show that gas shocks exert more persistent inflationary effects than oil, as gas is the marginal electricity-pricing fuel; \citet{Alao2023} confirm asymmetric output effects across the G7; and \citet{KilianRapson2025} show that transportation costs accounted for roughly half the discount on sanctioned Urals crude in 2022, indicating that freight dynamics constitute an independent transmission channel rather than a by-product of oil-market conditions. This body of evidence underscores the importance of distinguishing actual supply shocks from expectation-based transmission channels when evaluating the macroeconomic vulnerability of oil-importing economies \citep{BaumeisterPeersman2013}.

Quantifying this vulnerability exposes a methodological gap in the existing literature. Traditional Computable General Equilibrium (CGE) and Vector Autoregression (VAR)-based models impose linear, symmetric price transmission assumptions that conflict with the documented nonlinearity and asymmetry of energy pass-through, particularly under tail-risk scenarios where outcomes depart sharply from normal market conditions \citep{Atil2014, WorldBank2026}. Machine learning (ML) methods, particularly gradient-boosting ensembles, offer a natural alternative by capturing nonlinear dynamics without imposing an a priori functional form \citep{Friedman2001, Ke2017, Gu2020, LIU2024124261}, yet predictive accuracy alone cannot establish that a Hormuz disruption causally drives UK energy inflation rather than merely correlating with it. Resolving this requires an explicit causal framework: Directed Acyclic Graphs (DAG) and the backdoor criterion \citep{Pearl2009}, operationalised through DoWhy \citep{Sharma2020} and complemented by double and debiased machine learning \citep{cc2018}, provide the means to distinguish genuine transmission channels from spurious association. Coupling causal identification with structural counterfactual simulation further allows disruption scenarios to be propagated through an estimated transmission chain, yielding quantitative policy forecasts rather than qualitative risk narratives. Despite these advances, prior disruption analyses have focused predominantly on aggregate global impacts or Asian importers, leaving the UK post-Brexit, TTF-priced LNG exposure unmodelled within a unified forecasting and causal framework.

In light of these considerations, this paper assesses the effect that a potential disruption to Hormuz energy flows may exert on UK wholesale gas prices, consumer inflation, and industrial output. Using an integrated framework that combines nonlinear ensemble forecasting, DAG-based causal identification, and structural counterfactual simulation, the paper traces the transmission of Hormuz-related geopolitical shocks through shipping freight costs, exchange rates, and monetary policy into UK macroeconomic outcomes. In doing so, the study addresses an important gap in the literature concerning the UK-specific transmission mechanism, and examines whether geopolitical risk affects energy prices directly or operates through intermediate freight and financial channels. The main contributions of this paper are summarised as follows.

\begin{itemize}
    \item We introduce a domain-informed directed acyclic graph that encodes a four-tier transmission chain, running from Strait of Hormuz disruptions through freight, exchange-rate, and monetary-policy channels to UK consumer prices and industrial output, enabling causal identification rather than the reduced-form VAR association relied on in prior work.
    \item We show, using DoWhy backdoor regression, Double Machine Learning, and Granger causality across seventeen candidate treatments, that geopolitical risk exerts no statistically detectable direct effect on TTF gas prices once confounders are controlled, with its influence instead propagating indirectly through tanker freight costs and market volatility.
    \item We benchmark ten forecasting architectures on a daily panel of 2,703 observations from January 2019 to May 2026, finding that a Genetic-Algorithm-optimised Random Forest outperforms deep sequence models, and that SHAP attribution exposes a nonlinear freight-cost threshold beyond which shipping disruptions become economically material for gas prices.
    \item We propagate three counterfactual Hormuz disruption scenarios, calibrated against the 2024 Red Sea crisis and the 1990 Gulf Crisis, through the structural mediation chain to quantify implied UK inflation and industrial-output effects, providing a transparent, indicator-based framework for monitoring energy resilience.
\end{itemize}

\section{Experimental Results}
\subsection{Forecasting Results}
\noindent Within the DL group, GA-StackedGRU records the largest improvement ($\Delta$MAE $= -0.680$, $-$20.7\%), reaching MAE = 2.600 and $R^{2}$ = 0.852, while GA-TCN-LSTM achieves MAE = 2.766 ($-$10.8\%) and GA-LSTM reaches MAE = 3.366 ($-$11.0\%). GA-TCN records only a negligible gain ($-$1.2\%), remaining the weakest DL architecture.
Across all conditions, the GA-optimised Random Forest achieves the best overall performance (MAE = 1.106 GBP/MWh, $R^{2}$ = 0.964, wMAPE = 2.47\%), leading on both variance explained and the random-walk benchmark, while the GA-optimised ElasticNet achieves a slightly lower MAE (1.094 GBP/MWh). Notably, the best GA-optimised DL model (GA-StackedGRU, MAE = 2.600 GBP/MWh) remains approximately 2.4 times less accurate than the top tree-based model, a result consistent with the theoretical expectation that recurrent architectures require substantially larger datasets to overcome the sample-efficiency advantage of tree-based ensembles on continuous tabular data.

\begin{figure*}[!ht]
    \centering
    \includegraphics[width=1\linewidth]{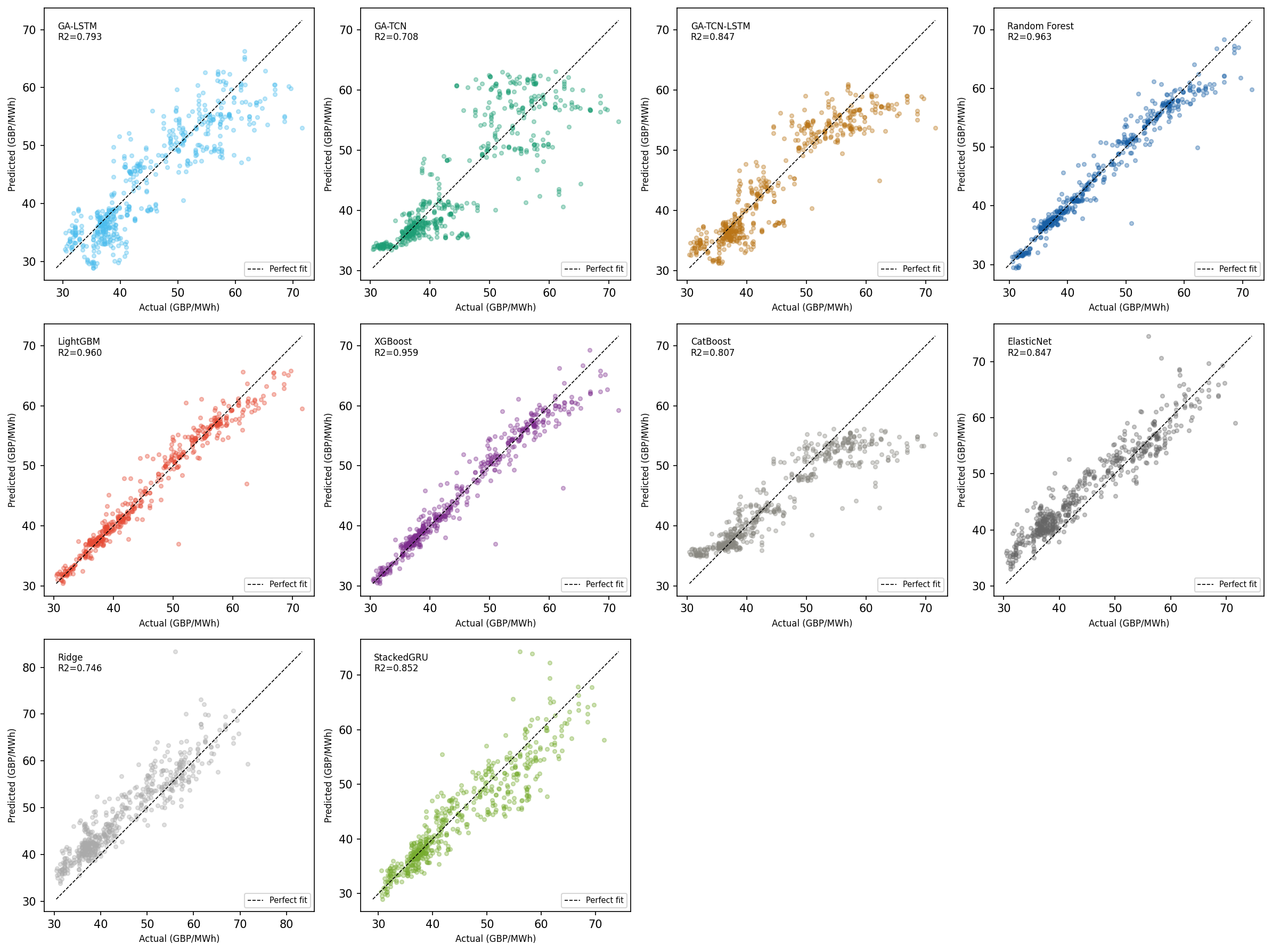}
    \caption{Predicted versus actual TTF price (GBP/MWh) on the test set for all ten architectures, with the dashed line denoting perfect fit.}
    \label{fig:scatter}
\end{figure*}

\begin{figure*}[!ht]
    \centering
    \includegraphics[width=1\linewidth]{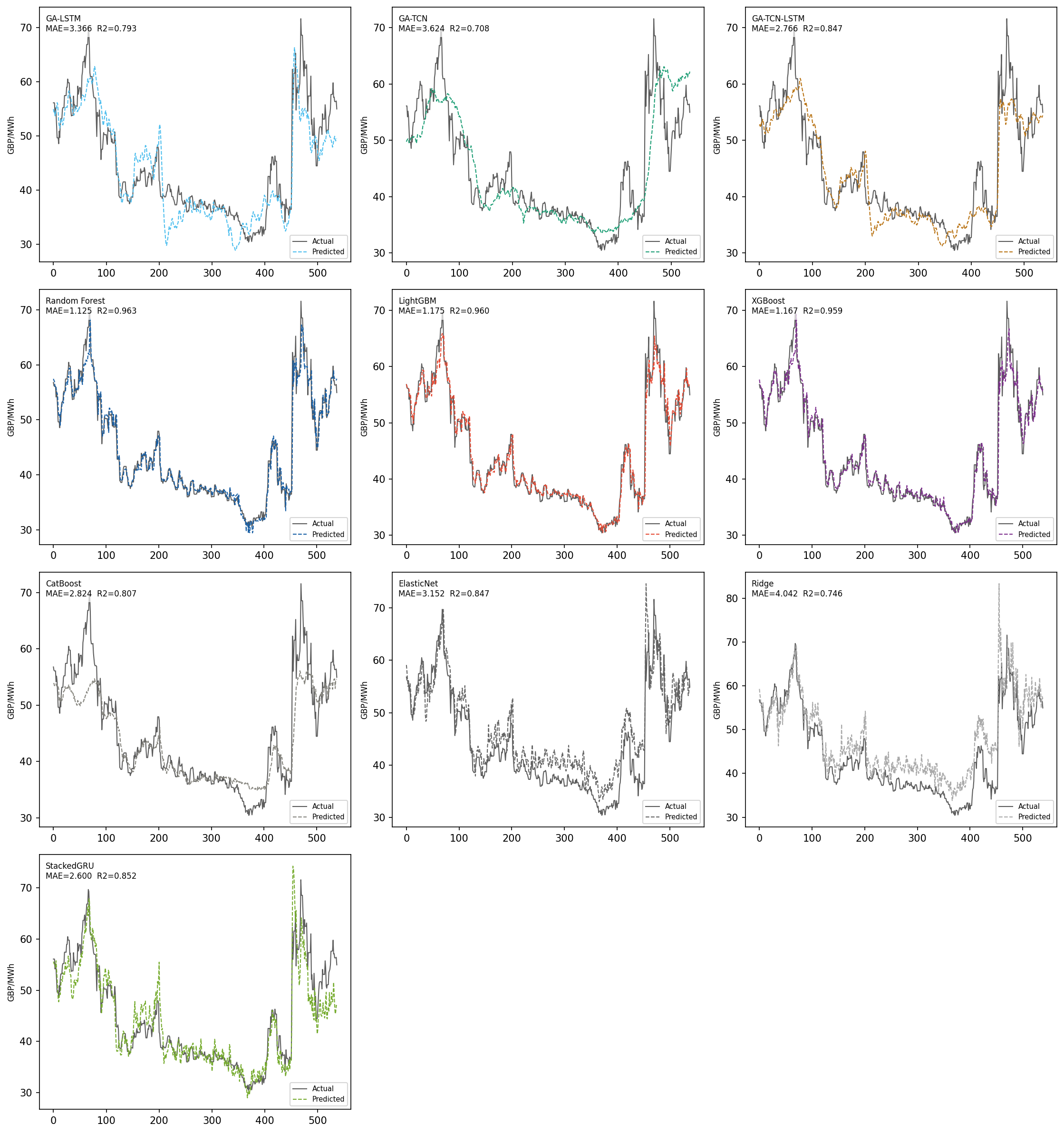}
    \caption{Predicted versus actual TTF price (GBP/MWh) trajectories on the test set for all ten architectures. }
    \label{fig:predictions}
\end{figure*}

\noindent\textbf{Qualitative results.} Figures~\ref{fig:scatter} and \ref{fig:predictions} corroborate the quantitative data of Table~\ref{tab:all_models}, while revealing systematic behavioral differences across model classes. Tree-based models track the test-set price level closely, with scatter plots showing tight clustering around the identity diagonal for Random Forest, LightGBM, and XGBoost, consistent with wMAPE below 2.7\%. The test window is comparatively narrow and near-stationary (30.43 to 71.60 GBP/MWh) relative to the training period, which spans the 2021 to 2022 crisis with peaks near 401~GBP/MWh; under these conditions lagged-price features dominate tree-based predictions, yielding accurate level tracking but limited directional signal.

Deep learning architectures show a different failure mode. GA-StackedGRU and GA-TCN-LSTM achieve the highest $R^2$ in their group (0.852, 0.847), yet exhibit lag-induced smoothing that compresses predicted amplitude and causes systematic under- and over-estimation at price turning points. GA-TCN produces the largest scatter, consistent with its lower $R^2$ of 0.708 and limited receptive field. Linear models show a related pattern: ElasticNet and Ridge over-predict at low prices and under-predict at high prices, visible as a rotation of the point cloud away from the diagonal, reflecting the inability of a linear form to capture the asymmetric, regime-dependent relationship between predictors and TTF prices.

\subsection{Causal Inference Results}
\begin{figure*}
    \centering
    \includegraphics[width=1\linewidth]{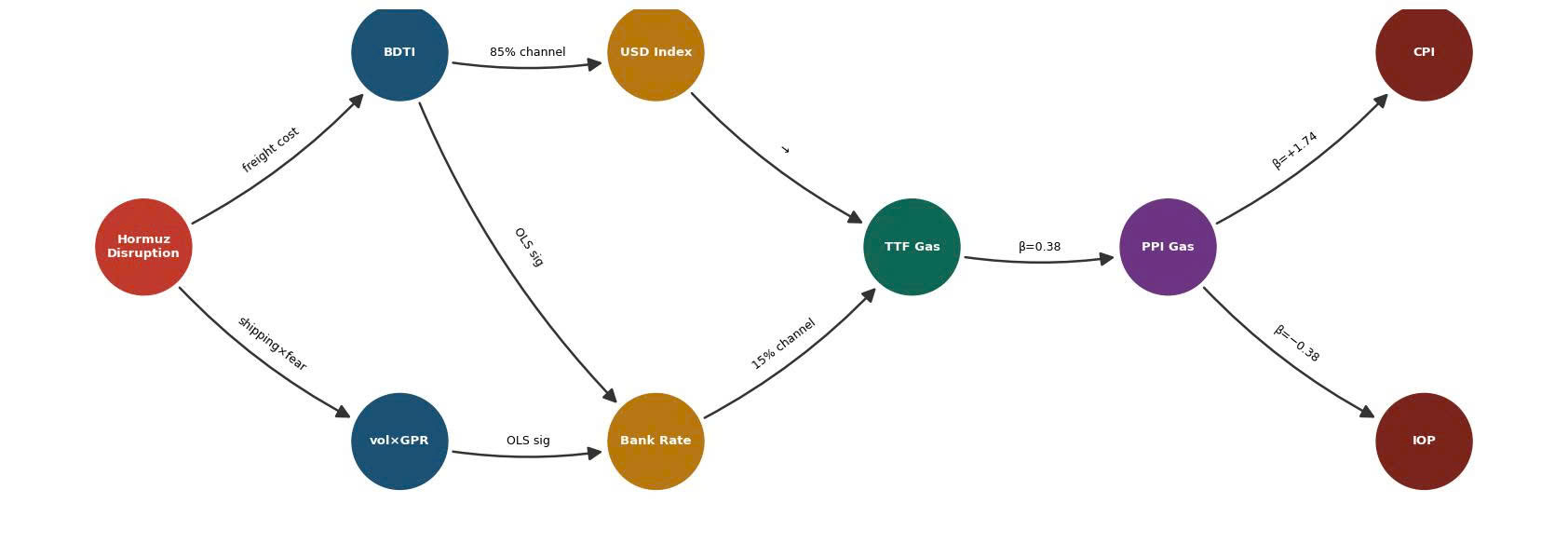}
    \caption{Estimated causal DAG for the Hormuz-to-UK transmission chain. Edge labels denote estimated structural OLS coefficients and significance.}
    \label{fig:graph}
\end{figure*}

To examine the causal relationships between macroeconomic, geopolitical, and TTF price variables, this study employs three complementary methods: Granger causality tests to assess temporal precedence, DML to estimate the ATE after controlling for confounders, and DoWhy with a DAG-based identification strategy. The estimated DAG structure is shown in Figure~\ref{fig:graph}, and consolidated results are presented in Table~\ref{tab:causal_inference}.

\texttt{BDTI} and \texttt{ships$\times$GPR} emerge as the variables most consistently exhibiting Granger causality with $\Delta$TTF ($p = 0.0014$, $0.0051$). \texttt{vol$\times$GPR} attains DML significance but falls marginally short of the Granger threshold ($p = 0.0507$), suggesting a contemporaneous rather than lagged effect. The DML ATE for BDTI is $+0.0088$~GBP/MWh per unit (95\% CI: $[+0.0007, +0.0168]$), indicating a positive causal effect of freight costs on TTF after controlling for confounders. GPR and GPR\_Threat exhibit short-lag Granger causality ($p<0.05$) yet small, insignificant DML ATEs, suggesting geopolitical risk affects TTF indirectly through freight and financial channels rather than directly, consistent with the BDTI and vol$\times$GPR pathways shown in Figure~\ref{fig:graph}. \texttt{Bank\_Rate} achieves strong Granger significance ($p<0.0001$) with a wide, insignificant DML confidence interval, consistent with its role as a mediator rather than an independent treatment. \texttt{PPI\_Petroleum\_HomeMarket} is the notable exception, significant in both frameworks (ATE $= +1.8503$, CI: $[+0.844, +2.856]$), reflecting the largest directly causal effect on TTF among the variables examined.

Table~\ref{tab:structural_ols} presents the three-tier mediation chain estimated via structural OLS, mirroring the pathways visualised in Figure~\ref{fig:graph}. At Tier~2, BDTI exerts a positive effect on USD\_Index ($\hat{\beta} = +0.164$, $R^2=0.642$) and a negative effect on Bank\_Rate ($\hat{\beta} = -0.041$, $R^2=0.934$), while \texttt{vol$\times$GPR} raises Bank\_Rate ($\hat{\beta} = +0.050$). At Tier~3, both mediators significantly affect TTF (USD\_Index: $\hat{\beta} = +0.574$; Bank\_Rate: $\hat{\beta} = -0.422$), though the low $R^2 = 0.151$ indicates TTF remains substantially driven by factors outside the model. At Tier~4, TTF transmits strongly to PPI\_Gas ($\hat{\beta} = +0.379$, $R^2=0.956$), which propagates to CPI ($\hat{\beta} = +1.739$) and exerts a negative effect on IOP ($\hat{\beta} = -0.381$). This identifies two parallel pathways, the exchange rate channel (BDTI $\to$ USD\_Index $\to$ TTF) and the interest rate channel (BDTI $\to$ Bank\_Rate $\to$ TTF). Together with the DML and Granger evidence above, these results indicate that maritime shipping disruptions affect TTF prices not through a direct channel but through mediation and amplification by monetary policy and exchange rate dynamics.

\subsection{Counterfactual Scenario Analysis for Strait of Hormuz Disruptions}
\begin{figure*}[!ht]
    \centering
    \includegraphics[width=\linewidth]{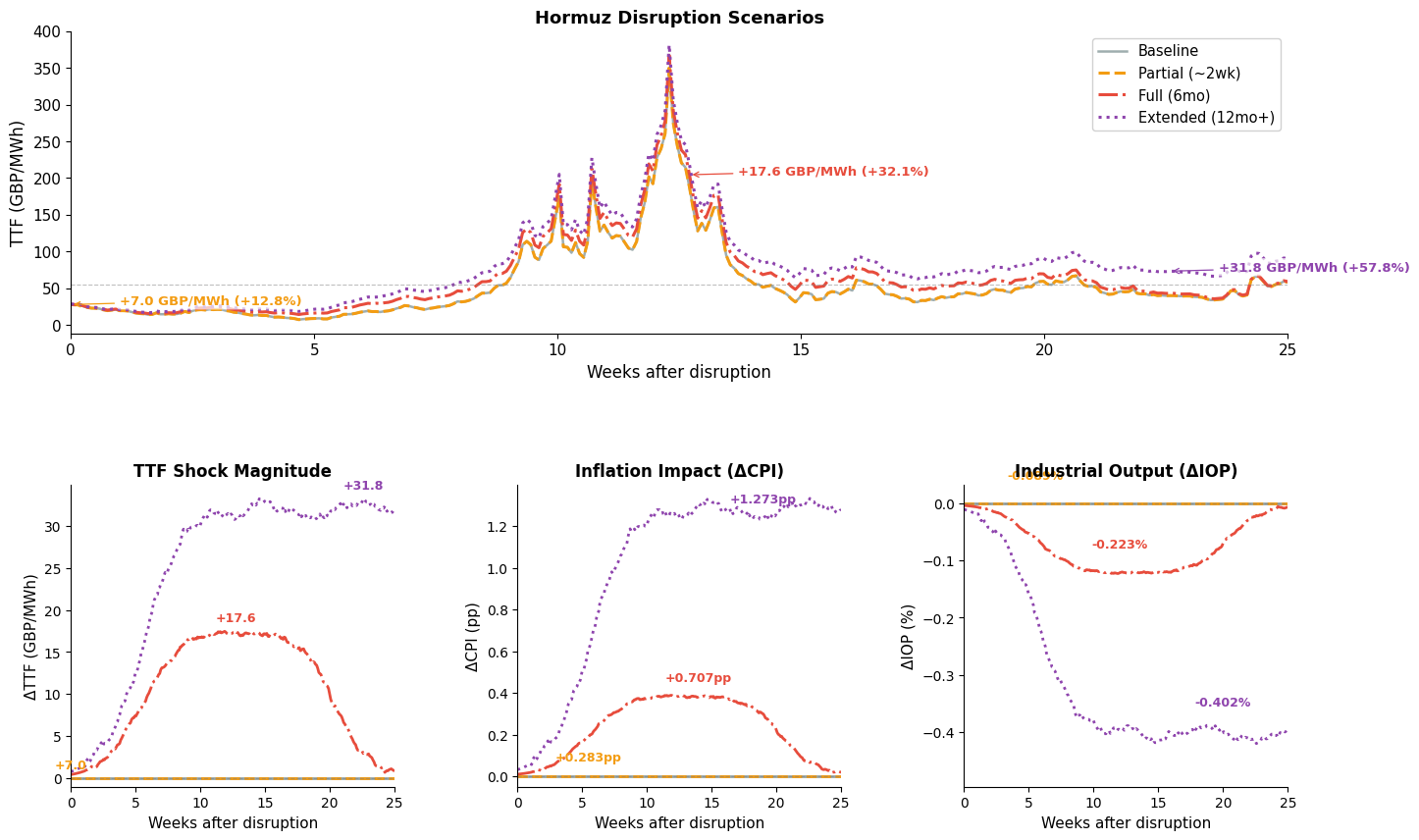}
    \caption{Weekly TTF trajectory under the three Hormuz disruption scenarios (top), and time-resolved impact on TTF shock magnitude, UK CPI, and industrial output (IOP) over the 25-week simulation horizon (bottom). The Partial scenario peaks at $+7.0$~GBP/MWh ($+12.8\%$), the Full scenario at $+17.6$~GBP/MWh ($+32.1\%$), and the Extended scenario at $+31.8$~GBP/MWh ($+57.8\%$), with proportionally larger and more persistent downstream effects on CPI and IOP under the Extended scenario.}
    \label{fig:scenario}
\end{figure*}

Building on the causal chain established in Table~\ref{tab:structural_ols}, this study
constructs three counterfactual scenarios with escalating severity,
benchmarked against a Baseline of TTF $= 54.96$~GBP/MWh. Each scenario
perturbs only BDTI and GPR volatility while holding all remaining
exogenous variables fixed at baseline (BDTI $= 1{,}107$;
GPR\_Threat $= 239.5$; vol$\times$GPR $= 33{,}791{,}021$). Shocks
propagate through two channels, the USD Index (exchange rate, 85\% of
total impact) and Bank Rate (monetary policy, 15\%), according to the
structural OLS coefficients from Table~\ref{tab:structural_ols}. Results are summarised
in Table~\ref{tab:counterfactual} and visualised in
Figure~\ref{fig:scenario}.

The \textbf{Partial (${\sim}$2-week) scenario} reflects a short-lived tension that has not yet materially disrupted LNG shipping flows. Shocks of BDTI $+40\%$ and GPR volatility $+25\%$ yield a TTF increase of $+7.05$~GBP/MWh ($62.01$~GBP/MWh, $+12.8\%$), with the exchange rate channel accounting for 85\% of the effect. Downstream, UK CPI rises by $0.283$~pp while industrial output contracts by $0.089$~pp, an impact that remains contained provided the disruption does not persist.
The \textbf{Full (6-month) scenario} corresponds to an escalation comparable to the 1990 Gulf Crisis. Shocks of BDTI $+100\%$ and GPR volatility $+50\%$ yield $\Delta\text{TTF} = +17.64$~GBP/MWh ($72.60$~GBP/MWh, $+32.1\%$), with $\Delta\text{CPI} = +0.707$~pp and $\Delta\text{IOP} = -0.223\%$, approaching the threshold at which the BoE would typically weigh rate-path adjustments to prevent energy-driven inflation from spreading.
The \textbf{Extended (12$+$-month) scenario} represents the most severe case, assuming a prolonged conflict exceeding twelve months. Shocks of BDTI $+180\%$ and GPR volatility $+80\%$ push TTF to $86.72$~GBP/MWh ($+57.8\%$), with $\Delta\text{CPI} = +1.273$~pp and $\Delta\text{IOP} = -0.402\%$, posing a material stagflation risk for an economy as gas-import-dependent as the UK.

\begin{figure*}[!ht]
    \centering
    \includegraphics[width=0.95\linewidth]{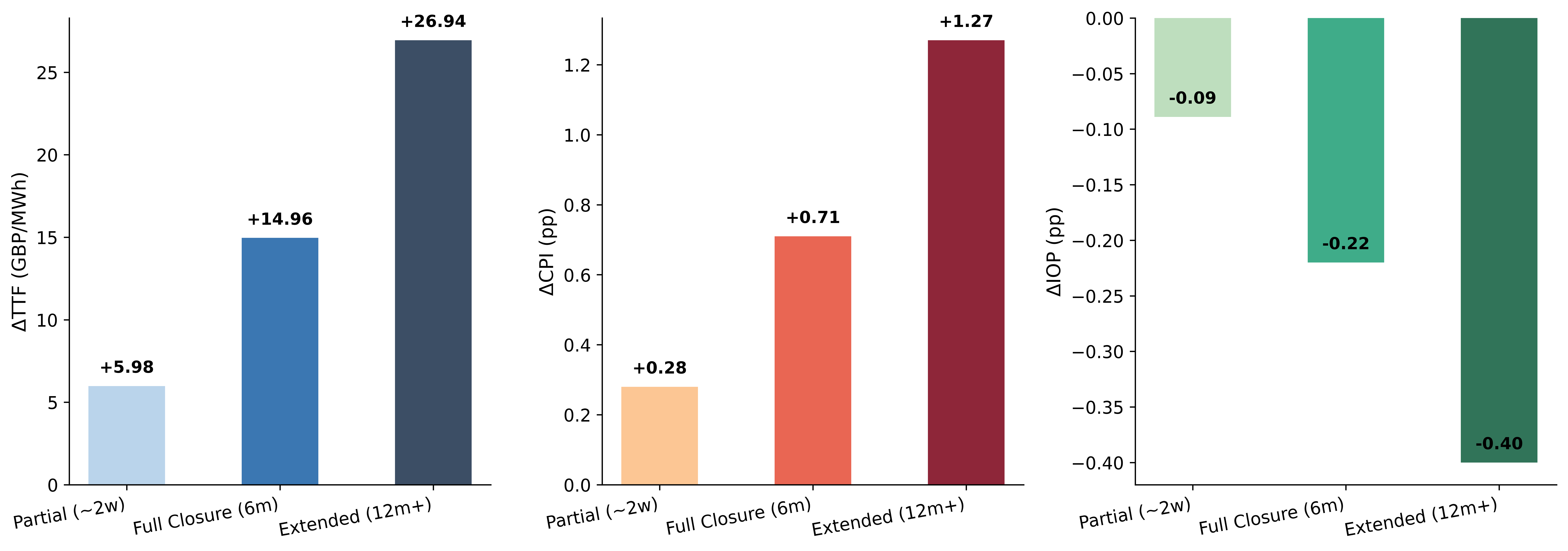}
    \caption{Peak impact estimates by scenario for $\Delta$TTF
    (GBP/MWh), $\Delta$CPI (pp), and $\Delta$IOP (pp).}
    \label{fig:scenario_comparison}
\end{figure*}

\begin{figure}
    \centering
    \includegraphics[width=0.8\linewidth]{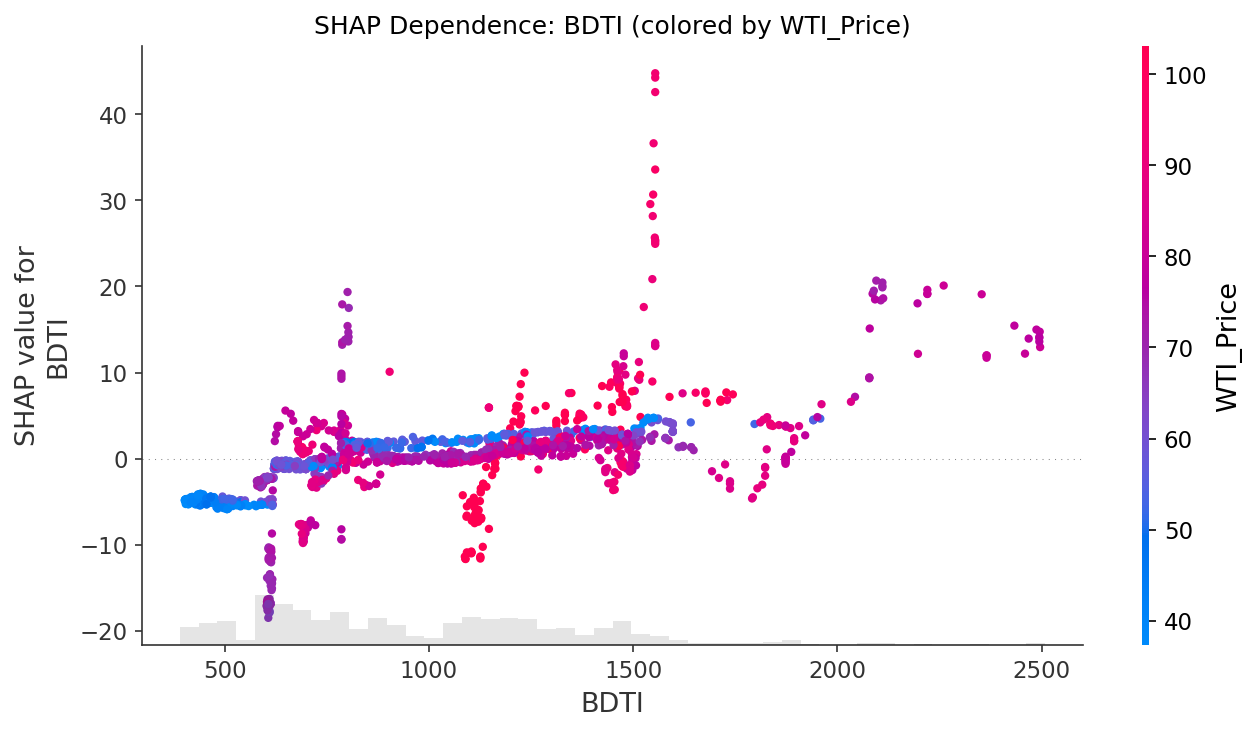}
    \caption{Dependence plot for BDTI, coloured by WTI price, showing a nonlinear threshold effect above approximately 1,200 points.}
    \label{fig:shap_dependence}
\end{figure}

Figure~\ref{fig:scenario} illustrates the weekly TTF trajectory across all three scenarios, while Figure~\ref{fig:scenario_comparison} consolidates peak impact estimates for $\Delta$TTF, $\Delta$CPI, and $\Delta$IOP. A notable feature is the near-linearity of the shock-response relationship, with TTF impact scaling approximately in proportion to shock intensity, and a stable 85/15 split between the exchange rate and monetary policy channels across all scenarios. However, Figure~\ref{fig:shap_dependence} shows a clear asymmetry in the empirical BDTI-TTF relationship: SHAP values transition from negative to positive around BDTI $\approx 600$-$700$ and rise sharply toward a local peak near BDTI $\approx 1{,}500$. Since the Baseline BDTI already stands at $1{,}107$, the Extended scenario operates well within this nonlinear regime, implying the actual TTF impact could exceed the linear estimate. All three scenarios further assume a one-directional shock, varying only BDTI and GPR volatility while holding Brent, WTI, VIX, CBOE Crude Oil OVX, and exchange rates at baseline; a real disruption would trigger simultaneous reactions across these dimensions, and nonlinear interactions among them may amplify or offset the TTF impact in ways univariate simulation cannot capture. The estimates in Table~\ref{tab:counterfactual} should accordingly be interpreted as marginal effects attributable to the shipping-geopolitical channel, rather than comprehensive forecasts under realistic crisis conditions.

\subsection{SHAP Feature Attribution and Explainability}
To interpret the decision mechanism of the best-performing model, a SHAP analysis was conducted using TreeExplainer on 800 training observations, with SHAP values aggregated across the full 11-step sliding window to map temporal contributions back into the original feature space.

\begin{figure}
    \centering
    \includegraphics[width=0.8\linewidth]{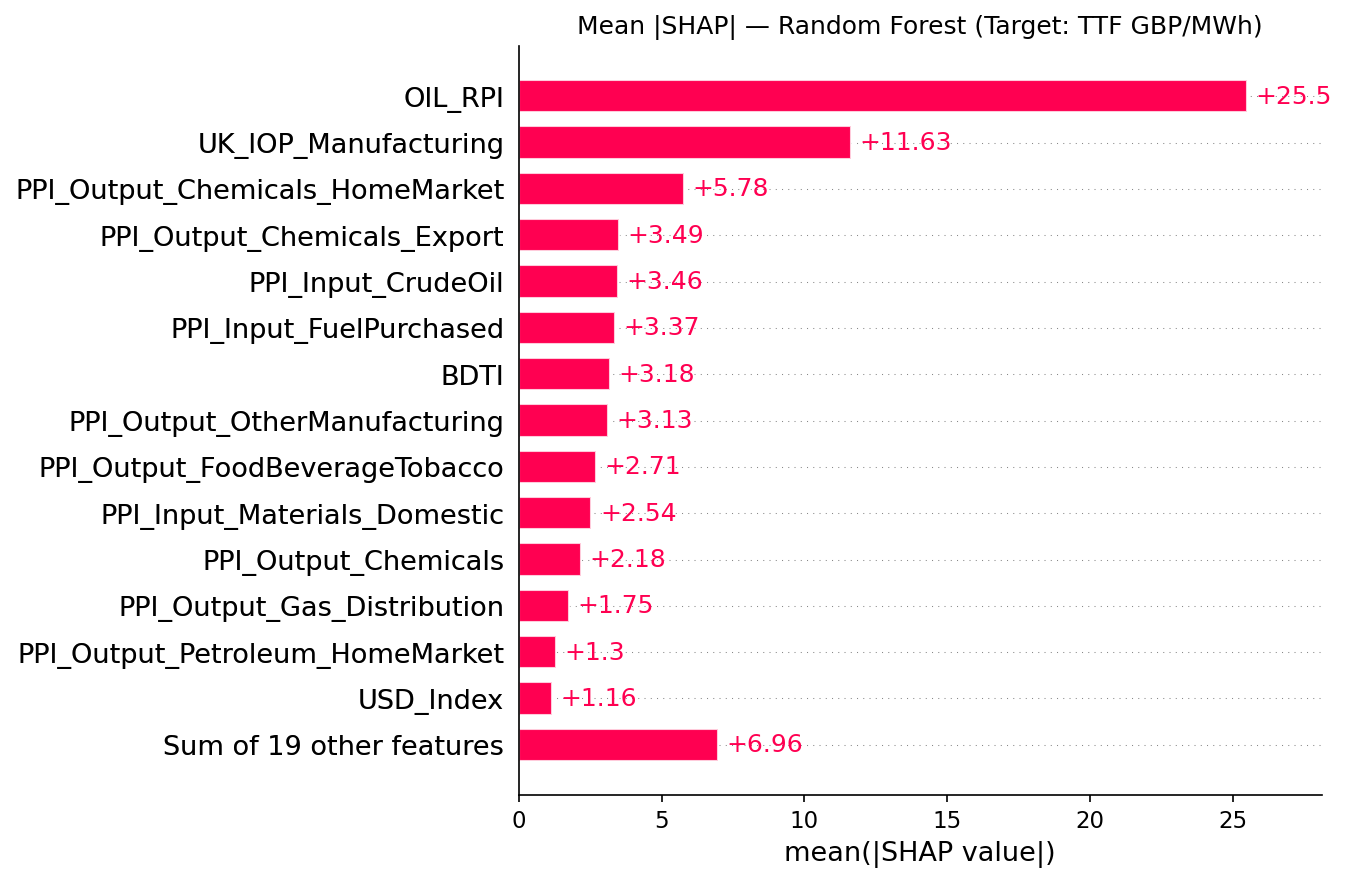}
    \caption{Global feature importance, mean absolute SHAP values for the top features driving the GA-RandomForest forecast.}
    \label{fig:shap_importance}
\end{figure}

Figure~\ref{fig:shap_importance} indicates that \texttt{OIL\_RPI} is the most influential predictor (mean $|\text{SHAP}| = 25.5$~GBP/MWh), more than twice that of the second-ranked variable, \texttt{UK\_IOP\_Manufacturing} ($11.63$~GBP/MWh); together these explain approximately 47.5\% of total feature contribution. Several PPI sub-indices, including \texttt{PPI\_Input\_CrudeOil} ($3.46$) and \texttt{PPI\_Input\_FuelPurchased} ($3.37$), form a middle tier of importance, while \texttt{BDTI}, ranked seventh ($3.18$), provides a secondary but relevant signal relative to domestic price indicators.

\begin{figure}
    \centering
    \includegraphics[width=0.8\linewidth]{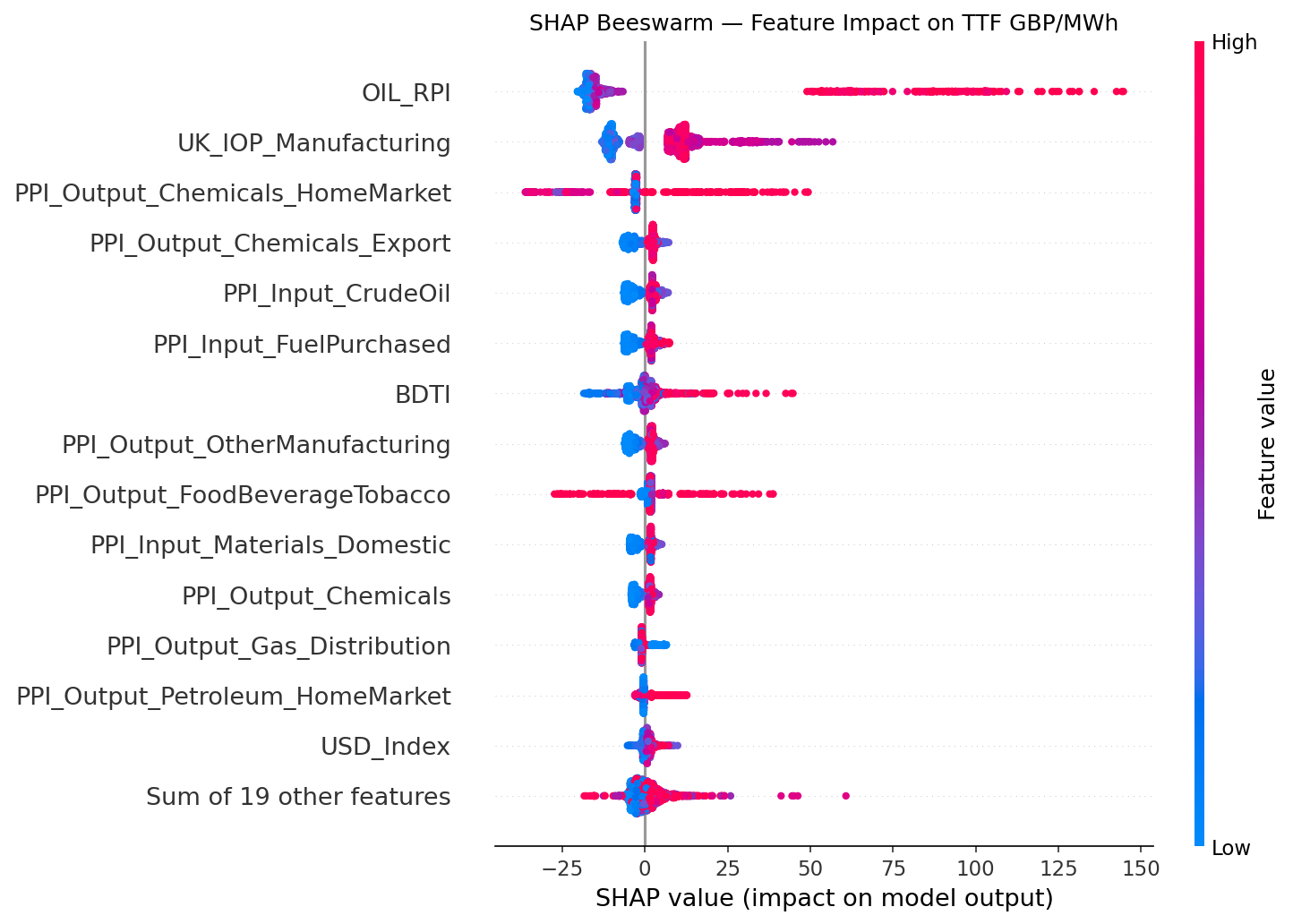}
    \caption{Beeswarm summary plot showing the direction and distribution of SHAP values across observations for each of the top-ranked features.}
    \label{fig:shap_beeswarm}
\end{figure}

Figure~\ref{fig:shap_beeswarm} reveals the directional effect of each exogenous feature: high values of \texttt{OIL\_RPI} and \texttt{UK\_IOP\_Manufacturing} push SHAP values upward, while feature effects for the PPI sub-indices are more dispersed and contribute smaller marginal adjustments to the forecast.
Figure~\ref{fig:shap_dependence} examines BDTI in detail and reveals a clear nonlinear threshold pattern. Below approximately $1{,}200$, SHAP values remain near zero or mildly negative, indicating limited price signal from routine freight-cost fluctuations. Above this threshold, SHAP values rise sharply, reaching up to $+40$~GBP/MWh at the highest observed BDTI levels, with the color gradient indicating
that this effect intensifies further under elevated WTI prices. This threshold implies that BDTI becomes economically material only under tail-risk disruption conditions, consistent with the SHAP nonlinearity discussed in the counterfactual scenario analysis.

\section{Material and Problem Formulation}
\subsection{Research Material}
In this paper, we constructed a daily multivariate dataset spanning January 2019 to mid-2026 (2,703 observations) designed to capture both the direct energy-market channel and the broader macro-financial transmission channel through which a Hormuz-related geopolitical shock could propagate into European natural gas prices. The dataset combines commodity prices, market volatility and geopolitical risk indices, Hormuz-specific shipping traffic, and UK/US macroeconomic indicators, aligned at a daily frequency, with lower-frequency series (monthly/event-based) forward-filled to match the daily index.

\begin{figure*}[!t]
    \centering
    \includegraphics[width=0.95\linewidth]{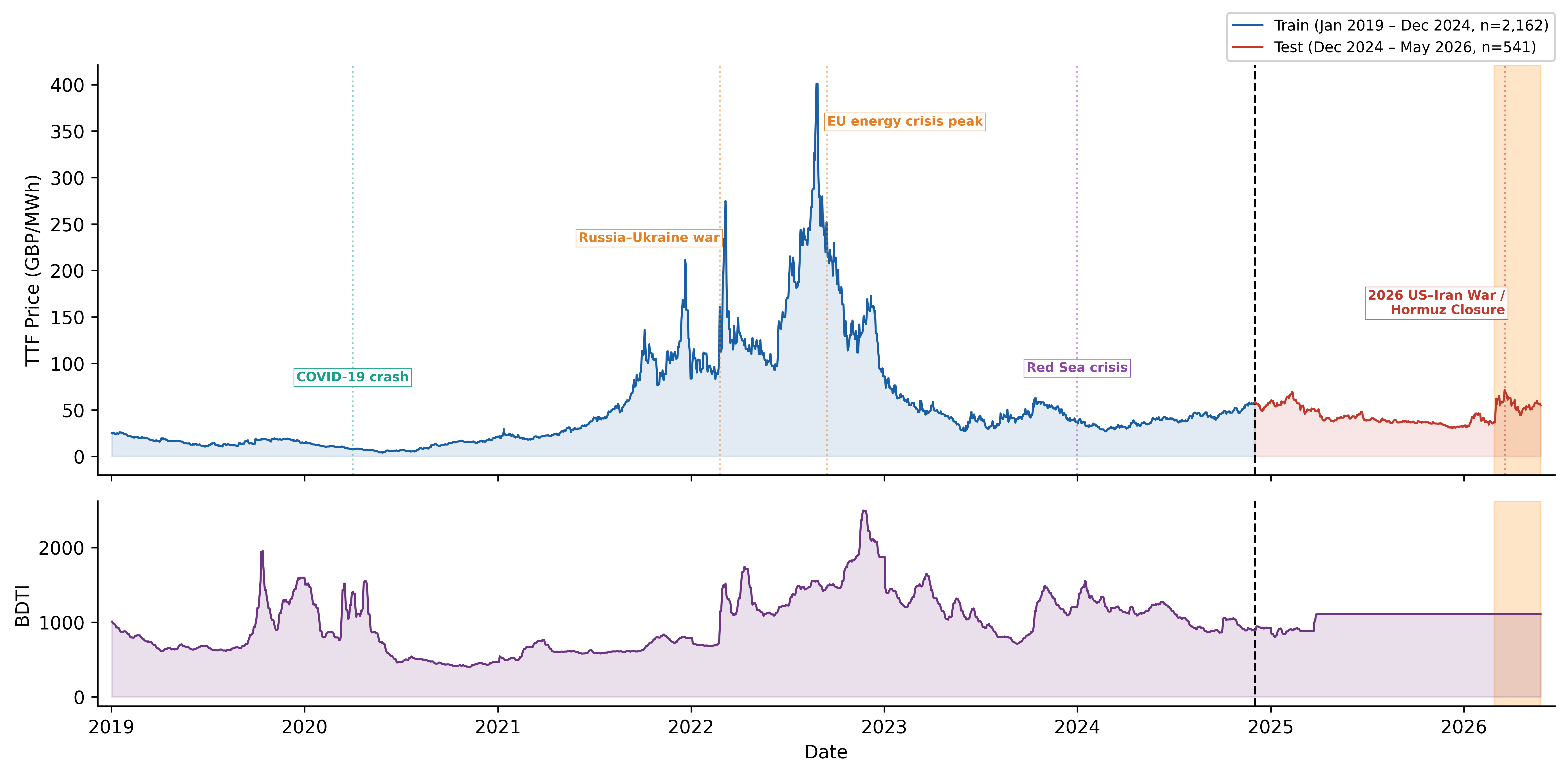}
    \caption{TTF natural gas price (GBP/MWh) and BDTI over the full sample (January 2019 -- May 2026, $T = 2{,}703$ observations). Upper panel: TTF series with the training partition in blue (January 2019 -- December 2024, $n = 2{,}162$) and the test partition in red (December 2024 -- May 2026, $n = 541$); the dashed line marks the 80/20 chronological train/test split. Annotated events include the COVID-19 demand crash (2020), the Russia--Ukraine war and EU energy crisis peak (2022), the Red Sea crisis (2024), and the 2026 US--Iran War and Hormuz closure (orange shading). Lower panel: concurrent BDTI trajectory, illustrating the co-movement between tanker freight costs and TTF repricing during crisis episodes.}
    \label{fig:data}
\end{figure*}

\paragraph{Oil and natural gas prices.} The two primary oil price series are the West Texas Intermediate (WTI) and Brent crude spot prices, denominated in USD per barrel and sourced from the U.S. Energy Information Administration (series RWTC and RBRTE) \citep{eia}. Brent is the more relevant benchmark for seaborne trade through the Strait of Hormuz, while WTI provides a point of comparison for isolating global versus regional transmission. TTF Dutch natural gas futures closing prices, denominated in EUR per MWh and obtained from Yahoo Finance (ticker TTF=F) \citep{yahoo}, are included as a proxy for UK gas import costs, since daily NBP prices are not available from free public sources. TTF and NBP move closely together under normal conditions, though the two can diverge during UK-specific supply events. The full TTF price trajectory alongside the concurrent BDTI series is shown in Figure~\ref{fig:data}.

\paragraph{Market volatility.} The Volatility Index (VIX), sourced from the CBOE \citep{cboe_fred}, captures broad equity market uncertainty and serves as a measure of global risk appetite. The CBOE Crude Oil ETF Volatility Index (OVXCLS), obtained via Federal Reserve Economic Data (FRED) \citep{cboe_fred}, measures implied volatility in WTI crude oil options and reflects energy-market-specific uncertainty more directly. This distinction matters because oil supply disruptions through Hormuz would be expected to raise energy-specific volatility even when broader financial markets remain calm.

\paragraph{Geopolitical risk.} Geopolitical risk is measured using the daily Geopolitical Risk Index (GPR) of \citet{Caldara2022}, constructed from automated text analysis of newspaper coverage of geopolitical tensions. Three series from this dataset are used: the headline GPR index (GPRD), GPR Acts (GPRD\_ACT), which captures realised events, and GPR Threats (GPRD\_THREAT), which reflects anticipated risks. Separating acts from threats allows the analysis to distinguish between price effects that occur when a disruption materialises versus those driven by the anticipation of one.
\paragraph{Strait of Hormuz shipping traffic.} Daily vessel arrival counts and cargo volumes for the Hormuz chokepoint are obtained from the IMF PortWatch platform \citep{portwatch}, which monitors global shipping using satellite-based automatic identification system data. Both series are disaggregated into five ship types, namely container, dry bulk, general cargo, roll-on/roll-off, and tanker. The tanker category is the most directly relevant to this study, as it captures the flow of crude oil and petroleum products: over the sample, an average of 51.8 tanker vessels transited per day, carrying approximately 2.47 million tonnes. The traffic series ends on 17 May 2026, leaving nine missing observations at the end of the dataset.

\begin{figure*}
    \centering
    \includegraphics[width=1\linewidth]{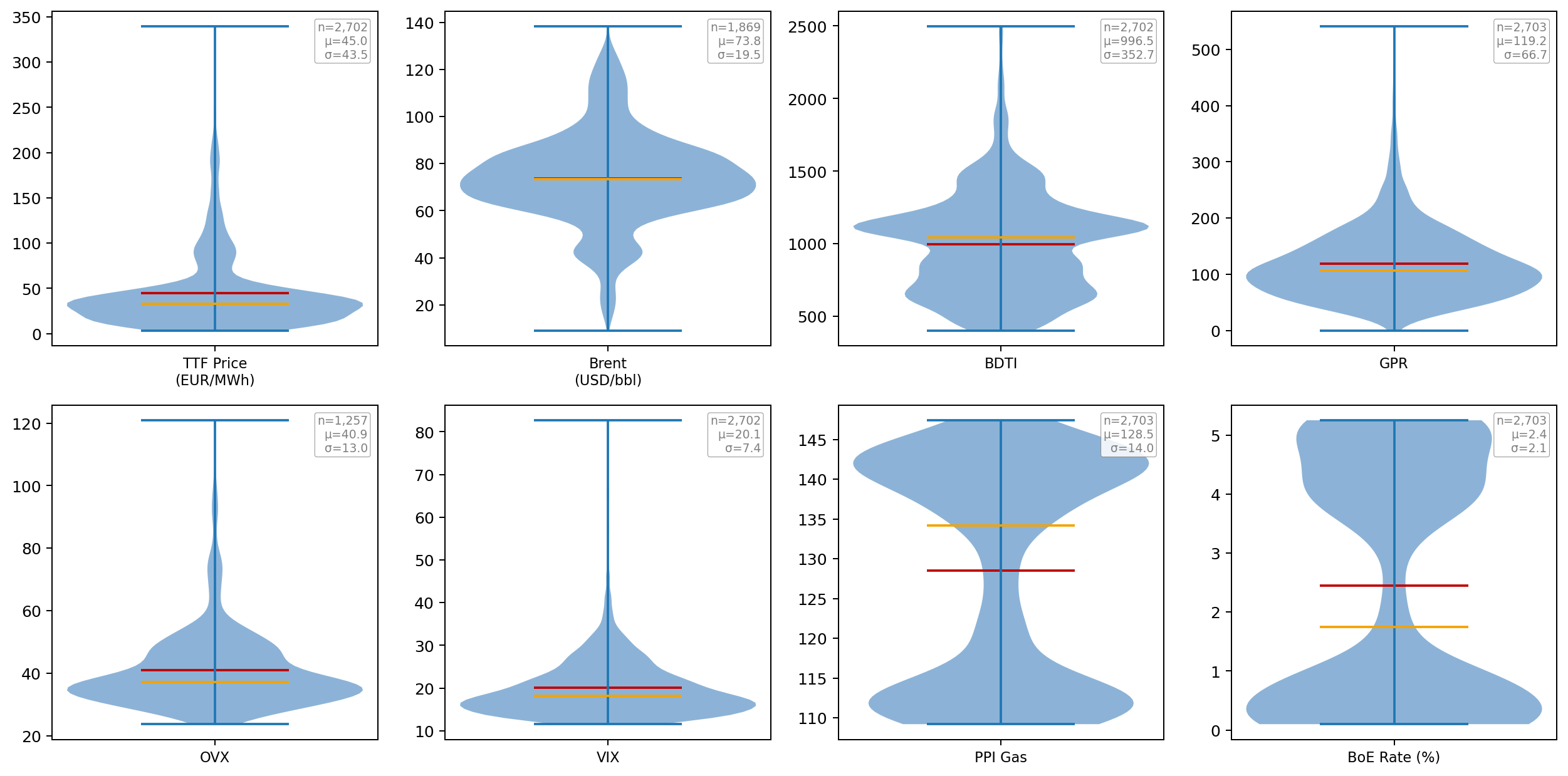}
    \caption{Marginal distributions of eight key variables over the
    full sample ($T = 2{,}703$ daily observations), shown as violin
    plots with overlaid median (red) and interquartile range (gold).
    TTF Price exhibits pronounced right skew ($\mu = 45.0$,
    $\sigma = 43.5$) driven by the 2022 crisis peak. BDTI
    ($\mu = 996.5$, $\sigma = 352.7$) and GPR ($\mu = 119.2$,
    $\sigma = 66.7$) show heavy upper tails reflecting episodic
    disruptions. BoE Rate ($\mu = 2.4\%$, $\sigma = 2.1\%$) is
    bimodal around the pre-2022 near-zero regime and the
    2023-2024 peak of 5.25\%.}
    \label{fig:violin}
\end{figure*}

\paragraph{Freight costs.} The BDTI, published by the Baltic Exchange \citep{baltic}, measures voyage charter rates for crude oil tankers across major shipping routes and responds quickly to route disruptions, including those that divert vessels away from the Strait of Hormuz toward longer alternative routes around the Cape of Good Hope. The index averaged 997 over the sample and reached a peak of 2,496 in late 2022. Coverage in the data obtained for this study ends on 31 March 2025; values after this date are forward-filled from the last available reading.
\paragraph{UK macroeconomic and financial variables.} A range of UK-specific variables, primarily from the Office for National Statistics (ONS) and the Bank of England (BoE), is included to capture the domestic transmission of external energy shocks. For inflation, the CPI annual rate (series D7G7) and the Consumer Prices Index including owner occupiers' housing costs (CPIH) annual rate (series L55O) represent the headline and housing-inclusive measures of UK consumer price inflation, while the Retail Price Index (RPI) component for motor fuels and oils (series CHZR) captures the pump-price dimension of oil cost pass-through and is referred to here as the Oil RPI \citep{ons}. For producer prices, eighteen Producer Price Index (PPI) series are drawn from the ONS PPI release \citep{ons_ppi}. Output price series cover all manufacturing (GHIP), petroleum and coke refining (GHED), electricity and gas (G6S2-G6S4), chemicals (GHIL), metal products (GHIM), and food, beverages and tobacco (GHIK), together with home market and export splits for petroleum and chemicals. Input price series cover crude oil (FUBK), fuel purchased (GBBV), imported materials (GC2G), and domestic materials (GB7R), with the crude oil input index being the most direct indicator of how oil price changes feed through into UK production costs. For industrial output, the ONS Index of Production (IOP) \citep{ons_iop} provides monthly output data for mining, manufacturing, energy and water supply (series K222), with a manufacturing sub-index (series K224) included given manufacturing's relatively higher exposure to energy input costs; both series are normalised to 2019 = 100 and forward-filled to daily frequency. For monetary policy, the BoE Bank Rate (series IUDBEDR) \citep{boe_rate} and the US Federal Funds Rate (FRED series DFF) \citep{fred_dff} are included to control for monetary policy conditions. The Bank Rate rose from 0.10\% in late 2021 to a peak of 5.25\% in August 2023, a tightening cycle driven in large part by the energy price surge following the Russia-Ukraine war. For exchange rates, four series are included: the GBP/USD daily and monthly average spot rates (series XUDLGBD) and the Sterling Effective Exchange Rate Index (series XUMABK69), both from the BoE \citep{boe}, and the US Dollar Broad Trade-Weighted Index (series DTWEXBGS) from FRED \citep{fred}. The dollar index is relevant because oil is globally priced in dollars, meaning that dollar movements affect the sterling cost of oil imports independently of the dollar oil price itself. The final dataset is summarized in Table~\ref{tab:data_sources}, and the marginal distributions of the eight most policy-relevant variables are outlined in Figure~\ref{fig:violin}.

\subsection{Data Splitting and Pre-processing}
\begin{figure}
    \centering
    \includegraphics[width=0.7\linewidth]{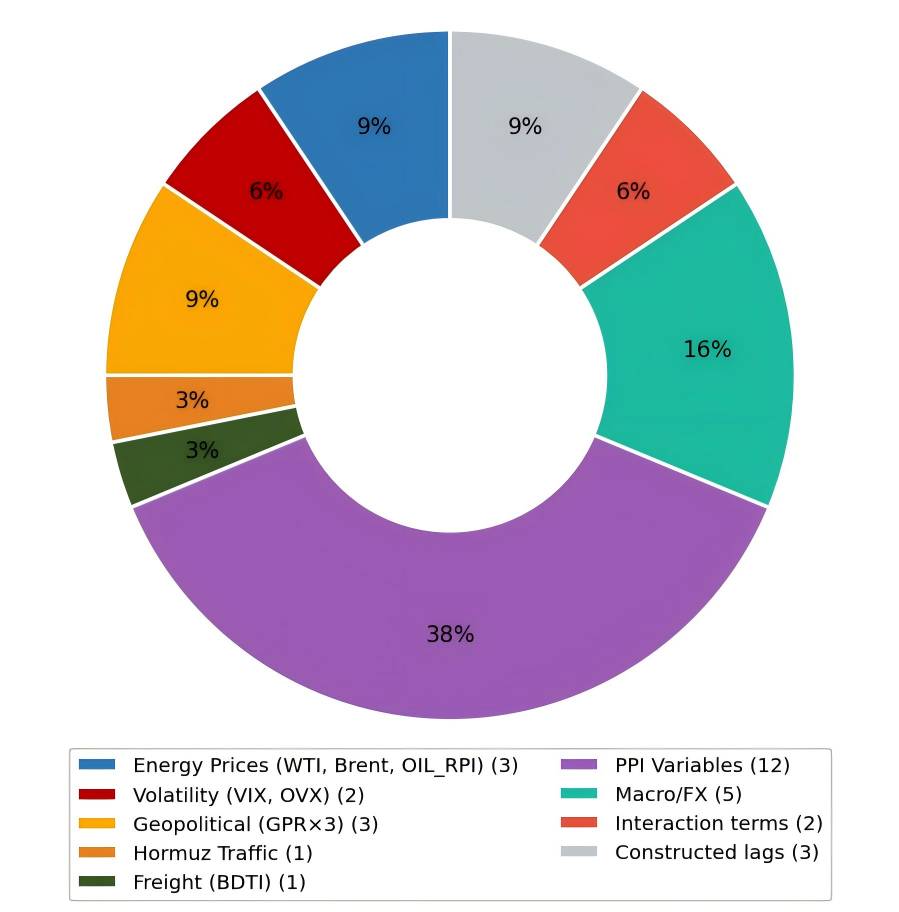}
    \caption{Composition of the 32 Spearman-selected features by variable group. PPI sub-indices dominate (38\%, 12 variables), followed by Macro/FX (16\%, 5 variables), geopolitical risk indicators (9\%, 3 variables), and constructed lags (9\%, 3 variables). Hormuz-specific maritime variables and interaction terms each contribute 6\%.}
    \label{fig:feature}
\end{figure}

Missing values arising from frequency mismatches and non-trading days were handled via forward-filling for stock-type series and linear interpolation for flow variables, with the resulting panel forming the basis for the empirical analysis in subsequent sections.  The dataset is split chronologically: 80\% for training (${\approx}\,2{,}162$ observations) and 20\% for evaluation (538 observations, January 2025 to May 2026). All features are normalised via MinMaxScaler fitted exclusively on $\mathcal{T}_{\mathrm{train}}$ and applied to $\mathcal{T}_{\mathrm{test}}$ without refit, preventing look-ahead bias. For ML models, $\mathbf{z}_t$ is flattened to a vector of dimension $w \cdot p$; for recurrent and convolutional architectures, the full three-dimensional tensor is preserved. The composition of the
resulting 32 Spearman-selected features by variable group is
summarised in Figure~\ref{fig:feature}.

\subsection{Problem Formulation}
Let $\mathcal{D} = \{(\mathbf{x}_t, y_t)\}_{t=1}^{T}$ denote a multivariate daily panel of $T = 2{,}703$ observations, where $\mathbf{x}_t \in \mathbb{R}^{p}$ is a vector of $p = 32$ Spearman-selected exogenous covariates and $y_t \in \mathbb{R}$ denotes the TTF natural gas closing price (GBP/MWh) at day $t$. Three formally distinct problems are addressed.
The first is a \textit{short-horizon forecasting} problem: given a sliding window $\mathbf{z}_t = [\mathbf{x}_{t-w+1}, \ldots, \mathbf{x}_t]$ of length $w$, the objective is to learn a mapping $f_{\boldsymbol{\theta}}$ that minimises one-step-ahead prediction error over the training partition; it is evaluated on a chronological holdout set ($|\mathcal{T}_{\mathrm{test}}| = 538$, January 2025-May 2026). Ten architectures are considered, encompassing gradient boosting ensembles, regularised linear models, and recurrent and convolutional deep networks.
The second is a \textit{causal identification} problem: given a set of $K = 17$ candidate treatment variables drawn from $\mathbf{x}_t$, the objective is to estimate the Average Treatment Effect (ATE) of each on $y_t$ after controlling for observed confounders, via backdoor adjustment over a DAG encoding the four-tier transmission chain $\text{Hormuz} \!\to\! \text{BDTI} \!\to\! \{\text{USD Index}, \text{Bank Rate}\} \!\to\! \text{TTF} \!\to\! \text{PPI}_{\text{Gas}} \!\to\! \{\text{CPI}, \text{IOP}\}$. Estimates are cross-validated against DML \citep{cc2018} and Granger causality tests.
The third is a \textit{counterfactual scenario simulation} problem: given the structural coefficients estimated from the mediation chain, exogenous Hormuz disruption shocks of escalating severity (Partial, $+40\%$ BDTI; Full, $+100\%$; and Extended, $+180\%$) are propagated through the transmission tiers to quantify implied changes in TTF, CPI, and the IOP.

\section{Methodology}
\subsection{Overview}
We propose a unified three-component framework for analysing the propagation of geopolitical energy shocks from the Strait of Hormuz to UK macroeconomic outcomes. Prior work on energy price forecasting has predominantly relied either on linear time-series models, which impose symmetric and stationary assumptions ill-suited to crisis-driven price dynamics, or on DL architectures evaluated in isolation from any causal structure \citep{Lago2018}. Furthermore, existing disruption analyses focus on aggregate global impacts or Asian importers \citep{Verschuur2025}, leaving the UK post-Brexit, TTF-priced LNG exposure structurally unmodelled. Our framework addresses these gaps by integrating nonlinear ensemble forecasting, DAG-based causal identification, and structural counterfactual simulation within a single coherent pipeline operating on a common $T = 2{,}703$-observation daily panel $\mathcal{D} = \{(\mathbf{x}_t, y_t)\}_{t=1}^{T}$, where $\mathbf{x}_t \in \mathbb{R}^{32}$ and $y_t$ denotes the TTF closing price in GBP/MWh.

\subsection{Model Selection and Learning Objective}
The forecasting component frames TTF price prediction as a supervised regression problem over a sliding-window panel. Let $p = 32$ denote the number of features retained after Spearman correlation filtering on $|\rho| > 0.3$ against the target $y_t$. For a window of length $w$, the input tensor at time $t$ is $\mathbf{z}_t = [\mathbf{x}_{t-w+1}, \ldots, \mathbf{x}_t] \in \mathbb{R}^{w \times p}$, and the learning objective is to find $f_{\boldsymbol{\theta}}$ such that $\hat{y}_{t+1} = f_{\boldsymbol{\theta}}(\mathbf{z}_t)$ minimises prediction error over $\mathcal{T}_{\mathrm{train}}$.
In this research, ten architectures were selected for generalization evaluation, with the tree-ensemble class comprising LightGBM \citep{Ke2017}, XGBoost \citep{Chen2016}, CatBoost \citep{Prokhorenkova2018}, and Random Forest \citep{breiman_random_nodate}, all receiving the flattened lag vector and trained with early stopping to prevent overfitting. The regularised linear class comprises ElasticNet and Ridge, both preceded by standard normalisation. The DL class comprises four sequence models, namely Stacked LSTM \citep{Hochreiter1997}, Stacked GRU \citep{Cho2014}, a Temporal Convolutional Network (TCN) \citep{Bai2018, Wang2021TCN}, and a TCN-LSTM hybrid ensemble. The TCN applies three stacked 1D convolutional layers, comprising two pointwise layers ($k=1$) for local feature extraction and one causal layer ($k=3$) for temporal dependency modelling, with the output extracted at the final timestep to preserve temporal ordering. To achieve more robust performance, we use a Genetic Algorithm (GA) \citep{Goldberg1989} as a population-based metaheuristic that navigates the discrete-continuous hyperparameter space without requiring gradient information or convexity assumptions.

\subsection{Model Evaluation}
All models are assessed on $\mathcal{T}_{\mathrm{test}}$ under a comprehensive evaluation suite capturing complementary dimensions of forecast quality. The primary metrics are MAE, RMSE, $R^2$, MAPE and wMAPE. MAE measures average absolute deviation in GBP/MWh,
\begin{equation}
    \mathrm{MAE} = \frac{1}{n}\sum_{t=1}^{n}|\hat{y}_t - y_t|.
\end{equation}
\noindent RMSE penalises large errors more heavily via squared residuals,
\begin{equation}
    \mathrm{RMSE} = \sqrt{\frac{1}{n}\sum_{t=1}^{n}(\hat{y}_t - y_t)^2}.
\end{equation}
\noindent The coefficient of determination $R^2$ quantifies the proportion of variance in $y_t$ explained by the model,
\begin{equation}
    R^2 = 1 - \frac{\sum_{t=1}^{n}(\hat{y}_t - y_t)^2}
                   {\sum_{t=1}^{n}(y_t - \bar{y})^2}.
\end{equation}
\noindent wMAPE is employed alongside standard MAPE given that TTF prices approach zero during low-demand periods, rendering pointwise percentage errors numerically unstable. By normalising against the sum of absolute actuals rather than individual observations, wMAPE yields a stable aggregate measure,
\begin{equation}
    \mathrm{wMAPE} = \frac{\sum_{t=1}^{n}|\hat{y}_t - y_t|}
                          {\sum_{t=1}^{n}|y_t|} \times 100.
\end{equation}

\subsection{DAG-Based Causal Identification}
\paragraph{Causal Graph Specification.}
A central contribution of this work is the construction of a domain-informed DAG encoding the complete transmission chain from Hormuz maritime disruptions to UK consumer prices, enabling principled causal identification rather than mere statistical association. Prior energy economics studies have largely relied on reduced-form VAR and Structural VAR frameworks \citep{Rubaszek2025, Adolfsen2024}, which conflate direct and mediated effects and impose linear, symmetric assumptions ill-suited to crisis-driven price regimes. Our DAG explicitly separates these pathways and permits identification of tier-specific causal magnitudes across four tiers. Tier 1 represents the exogenous Hormuz disruption shock, operationalised through the BDTI \citep{BalticExchange2024} and the interaction term
\begin{equation}
    \nu_t = \text{Vol\_Tanker\_tons}_t \cdot \text{GPR\_Threat}_t,
\end{equation}
\noindent which encodes the compound effect of simultaneous physical volume reduction and forward-looking geopolitical fear \citep{Caldara2022}. Tier 2 maps these shocks to two financial intermediaries: an exchange rate channel (BDTI $\to$ USD Index) and a monetary policy channel (BDTI, $\nu_t$ $\to$ Bank Rate). Tier 3 propagates the mediators to TTF (USD Index, Bank Rate $\to$ TTF), and Tier 4 captures downstream domestic transmission (TTF $\to$ PPI$_{\text{Gas}}$ $\to$ \{CPI, IOP\}). Identification requires the backdoor criterion \citep{Pearl2009} to hold: the confounder set
\begin{equation}
    \mathbf{C}_t = \{\text{WTI},\; \text{Brent},\; \text{OVX},\;
    \text{USD Index},\; \text{CPI},\; \text{Sterling TWI}\}
\end{equation}
\noindent must block all non-causal paths from each treatment $T_k$ to $y_t = \text{TTF}$. The DAG structure is validated through two refutation tests described below.

\paragraph{Multi-Method Estimation.}
To ensure robustness of causal claims, ATE estimation is conducted under three independent methods applied to the first-differenced, standardised training panel, with a treatment classified as causally active only when significance ($p < 0.05$) is achieved under at least two of the three methods.
\noindent\textbf{DoWhy Backdoor Regression.}
For each of the $K = 17$ candidate treatments, the ATE $\tau_k$ is estimated via the DoWhy backdoor linear regression estimator \citep{Sharma2020}, which regresses $y_t$ on $T_k$ while conditioning on $\mathbf{C}_t$ under the identified DAG. Formally,
\begin{equation}
    \hat{\tau}_k^{\mathrm{DoWhy}} =
    \mathbb{E}[y_t \mid T_k = t + 1,\, \mathbf{C}_t]
    - \mathbb{E}[y_t \mid T_k = t,\, \mathbf{C}_t].
\end{equation}
\noindent Each estimate is subjected to two refutation tests: random common cause injection, which adds a synthetic confounder to assess whether the ATE remains stable, and data subset refutation, which re-estimates the ATE on random subsamples to verify consistency \citep{Sharma2020}.

\noindent\textbf{Double Machine Learning.} As a semiparametric cross-validation of ATE magnitudes, we apply
DML \citep{cc2018}, which removes confounding via nonlinear residualisation before estimating the treatment effect. A \texttt{GradientBoostingRegressor} is used
for both nuisance functions $g_0(\mathbf{C}) = \mathbb{E}[y \mid \mathbf{C}]$ and $m_0(\mathbf{C}) = \mathbb{E}[T_k \mid \mathbf{C}]$ across five cross-fitting folds. The ATE is then recovered by the
partialled-out moment condition
\begin{equation}
    \hat{\tau}_k^{\mathrm{DML}} =
    \bigl(\tilde{\mathbf{T}}^{\top}\tilde{\mathbf{T}}\bigr)^{-1}
    \tilde{\mathbf{T}}^{\top}\tilde{\mathbf{y}},
\end{equation}
\noindent where $\tilde{\mathbf{T}} = \mathbf{T}_k - \hat{m}_0(\mathbf{C})$ and $\tilde{\mathbf{y}} = \mathbf{y} - \hat{g}_0(\mathbf{C})$ are the residualised treatment and outcome vectors, respectively. This cross-fitting procedure guarantees $\sqrt{n}$-consistent estimation of $\tau_k$ even when the nuisance functions are estimated at slower nonparametric rates \citep{cc2018}.
\noindent\textbf{Granger Causality.} Granger causality tests \citep{Granger1969} with lag order selected by AIC and Heteroskedasticity and Autocorrelation Consistent (HAC) standard errors provide a third check on temporal precedence for all $K$ treatments. For a bivariate system $(y_t, T_{k,t})$, the null hypothesis that $T_k$ does not Granger-cause $y_t$ is tested via the F-statistic of the augmented regression
\begin{equation}
    y_t = \alpha_0 + \sum_{l=1}^{L} \alpha_l y_{t-l}
        + \sum_{l=1}^{L} \gamma_l T_{k,t-l} + \varepsilon_t,
\end{equation}
\noindent where rejection of $H_0\text{: }\gamma_1 = \cdots = \gamma_L = 0$ at $p < 0.05$ constitutes evidence of temporal precedence from $T_k$ to TTF.
\paragraph{Structural Mediation Chain.}
Tier-wise causal effect magnitudes are quantified via structural Ordinary Least Squares (OLS), estimated on weekly-aggregated data for Tiers 2 and 3 and monthly-aggregated data for Tier 4, with Newey-West standard errors correcting for residual autocorrelation. The structural coefficient matrix $\boldsymbol{\beta}$ recovered from this chain is subsequently used as the basis for counterfactual scenario propagation. This aggregation strategy is motivated by the mismatch between the daily observation frequency and the policy-relevant timescales at which freight cost changes transmit to monetary and exchange rate conditions \citep{Tsay2010}, and serves to reduce the influence of intraday noise in daily financial series while preserving the directional dynamics of the transmission mechanism.

\subsection{Counterfactual Scenario Simulation}
A further contribution of this paper is the analytical propagation of structured Hormuz disruption shocks through the estimated four-tier causal chain, yielding quantitative scenario forecasts for UK TTF, CPI, and IOP under three escalating severity levels. This extends prior disruption analysis \citep{Hamilton1983, Kilian2009, Rubaszek2025, Adolfsen2024}, which has predominantly relied on calibration from historical
episodes without a formally identified structural model.
Let $\delta_{\mathrm{BDTI}}$ and $\delta_{\nu}$ denote the percentage deviations of BDTI and $\nu_t$ from their respective baselines ($\text{BDTI}_0 = 1{,}107$; $\nu_0 = 33{,}791{,}021$). Each shock is first converted to a standardised unit change $d_{\mathrm{BDTI}} = (\delta_{\mathrm{BDTI}} \cdot \text{BDTI}_0) / \sigma_{\mathrm{BDTI}}$ and $d_{\nu} = (\delta_{\nu} \cdot \nu_0) / \sigma_{\nu}$, where $\sigma$ denotes the training-set standard deviation. Tier 2 mediator changes are then recovered as
\begin{equation}
\begin{aligned}
\Delta \widetilde{\text{USD}}
&=
\beta_{\mathrm{BDTI} \to \mathrm{USD}}
\, d_{\mathrm{BDTI}}, \\
\Delta \widetilde{\text{BR}}
&=
\beta_{\mathrm{BDTI} \to \mathrm{BR}}
\, d_{\mathrm{BDTI}}
+
\beta_{\nu \to \mathrm{BR}}
\, d_{\nu}.
\end{aligned}
\end{equation}
\noindent and the total TTF impact decomposes across the two transmission channels as
\begin{align}
    \Delta y_{\mathrm{TTF}} &=
    \underbrace{
        \beta_{\mathrm{USD} \to \mathrm{TTF}}\,
        \Delta\widetilde{\text{USD}}
    }_{\text{exchange rate channel}}
    +\;
    \underbrace{
        \beta_{\mathrm{BR} \to \mathrm{TTF}}\,
        \Delta\widetilde{\text{BR}}
    }_{\text{monetary policy channel}},
\end{align}
\noindent back-transformed to GBP/MWh via $\sigma_{\mathrm{TTF}}$.
Downstream effects are recovered by further propagation through
the Tier 4 chain,
\begin{equation}
\begin{aligned}
\Delta \text{CPI}
&=
\beta_{\mathrm{PPI} \to \mathrm{CPI}}
\,\beta_{\mathrm{TTF} \to \mathrm{PPI}}
\,\frac{\Delta y_{\mathrm{TTF}}}{\sigma_{\mathrm{TTF,m}}}, \\
\Delta \text{IOP}
&=
\beta_{\mathrm{PPI} \to \mathrm{IOP}}
\,\beta_{\mathrm{TTF} \to \mathrm{PPI}}
\,\frac{\Delta y_{\mathrm{TTF}}}{\sigma_{\mathrm{TTF,m}}}.
\end{aligned}
\end{equation}
\noindent where $\sigma_{\mathrm{TTF,m}}$ denotes the monthly-scale standard deviation of TTF used in the Tier 4 regression. Three disruption scenarios are constructed with escalating severity: Partial ($\delta_{\mathrm{BDTI}} = {+}40\%$, $\delta_{\nu} = {+}25\%$), analogous to the 2024 Red Sea tanker rerouting episode \citep{Notteboom2024}, Full ($+100\%$, $+50\%$), comparable in magnitude to the 1990 Gulf Crisis supply shock \citep{Hamilton1983}, and Extended ($+180\%$, $+80\%$), representing a prolonged closure scenario consistent with the price peaks observed during the 2022 European energy crisis \citep{Adolfsen2024}. All scenarios perturb only $\delta_{\mathrm{BDTI}}$ and $\delta_{\nu}$, with all other exogenous variables held at baseline, so that the recovered effects represent marginal contributions of the shipping-geopolitical channel rather than comprehensive price forecasts under full crisis conditions.

\subsection{Implementation Details}
All experiments are implemented on a single NVIDIA T4 GPU in the Google Colab environment. DL models are trained with the Adam optimiser using MSE loss. The GA uses population size $N_{\mathrm{pop}} = 30$, maximum generations $G_{\max} = 20$, crossover probability $p_c = 0.8$, and mutation probability $p_m = 0.05$, requiring approximately 6 hours per architecture per full run. For LSTM, the GA search space spans number of layers $\in \{1,2,3\}$, hidden units $\in [128, 512]$, window size $w \in [7, 30]$, and batch size $\in [16, 64]$; for TCN, filter counts per layer are additionally optimised. GA-LSTM converged to 2 layers, 500 units, and $w = 11$, with ensemble weights $w_{\mathrm{TCN}} = 0.65$ and $w_{\mathrm{LSTM}} = 0.35$. For StackedGRU, hyperparameters are determined by an 8-trial random search over layer count $\in \{1,2,3\}$, hidden units $\in \{64,128,256\}$, dropout $\in \{0.0, 0.1, 0.2\}$, and window size $\in \{7,14,21\}$.

\section{Discussion}

\noindent\textbf{Central finding.} Reframed against the question of how a distant importer is exposed to a Hormuz disruption, the central result is that geopolitical risk does not reach UK gas prices directly. It operates through the physical and financial machinery of shipping, and it does so only once freight costs cross a nonlinear threshold. This recasts Hormuz risk from a diffuse sentiment shock into a freight-mediated, threshold-dependent vulnerability that can be tracked with observable, daily-frequency indicators.

\noindent\textbf{Causal findings.} GPR and GPR\_Threat exhibit short-lag Granger causality with TTF, yet their DML treatment effects are small and statistically undetectable once confounders are controlled. This absence of a detectable direct effect, rather than proof of no effect, indicates that geopolitical risk reaches TTF indirectly through shipping costs and financial volatility rather than through a direct sentiment channel. The interaction term $\nu_t = \text{Vol\_Tanker\_tons}_t \times \text{GPR\_Threat}_t$, which jointly captures physical disruption and geopolitical stress, is a more informative composite indicator than headline GPR alone. The mediation chain reveals an asymmetric Tier~2 mechanism in which BDTI shocks appreciate the USD Index but compress the Bank Rate, likely reflecting a policy trade-off in which deteriorating growth expectations constrained tightening despite rising inflation, while $\nu_t$ raises the Bank Rate through strengthened inflation expectations. The low Tier~3 explanatory power ($R^2 = 0.151$) confirms that most TTF variation stems from factors outside the model, such as European gas storage and weather-sensitive demand; freight is therefore best read as a significant and monitorable channel, not the dominant driver of gas prices. The strong Tier~4 pass-through to PPI\_Gas, CPI, and industrial output confirms a downstream amplification mechanism carrying a statistically significant output cost for UK manufacturing.

\noindent\textbf{Reconciling the modelled and realised magnitudes.} A natural question is why the Extended scenario implies a UK CPI increase of roughly 1.3 percentage points when the March 2026 closure was accompanied by inflation expected to exceed 5\%. The two figures are not directly comparable. Our scenario estimates isolate the marginal contribution of the shipping and geopolitical channel, holding Brent, WTI, VIX, OVX, and exchange rates at baseline, whereas the realised episode combined a full crude and gas repricing, currency movements, and demand effects acting simultaneously. The modelled figures should thus be read as the freight-mediated component of a broader shock rather than a total inflation forecast, and the gap between roughly 1.3 and 5 percentage points is itself a measure of how much of a Hormuz disruption transmits through channels outside shipping. Consistent with this, the near-linear scenario responses follow mechanically from the structural OLS coefficients, and given the SHAP nonlinearity above BDTI $\approx 1{,}200$, the Extended scenario, in which BDTI approaches $3{,}100$, should be treated as a conservative lower bound.

\noindent\textbf{Resilience levers.} Translated into actionable levers, the findings point in three directions. First, because freight cost becomes economically material for gas prices only beyond a threshold near BDTI $\approx 1{,}200$, and the sample baseline of $1{,}107$ already sits just below it, BDTI offers a concrete early-warning indicator: sustained readings above this level signal that UK gas prices are entering the regime in which shipping disruptions transmit sharply, providing lead time to release strategic inventories or secure alternative cargoes. Second, the asymmetric monetary response, in which freight shocks compress the Bank Rate while geopolitical stress pushes it upward, implies that a supply-driven shock is poorly suited to interest-rate policy alone, so targeted fiscal buffers may absorb the energy-cost component more effectively than monetary tightening. Third, the strong Tier~4 pass-through identifies where resilience investment, principally storage adequacy and diversified, non-TTF-linked supply, yields the largest downstream dividend by weakening transmission from wholesale gas to consumer prices and industrial output.

\section{Conclusion and Limitations}
This paper proposed a unified framework for assessing how a Strait of Hormuz disruption transmits to the UK macroeconomy, combining a machine-learning forecasting stage used as an instrument for interpretation rather than as an end in itself, SHAP-based explainability, a causal inference analysis distinguishing genuine transmission channels from spurious associations, and a DAG-informed structural mediation model linking maritime freight shocks to consumer prices and industrial output.

On the forecasting dimension, a GA-optimised Random Forest attains the closest out-of-sample fit (MAE = 1.106~GBP/MWh, $R^2 = 0.964$) and, more importantly, the most stable feature attributions, which is why it is carried forward to anchor the causal and scenario analysis; its SHAP profile concentrates predictive signal in \texttt{OIL\_RPI}, \texttt{UK\_IOP\_Manufacturing}, and \texttt{PPI\_Output\_Chemicals\_HomeMarket}, and reveals a nonlinear BDTI threshold near 1,200 that linear models would miss. On the causal dimension, DML estimation shows that geopolitical risk indices exert no statistically detectable direct effect on TTF once confounders are controlled, with their influence instead operating through freight costs (BDTI) and market volatility (OVX); the low explanatory power at Tier~3 indicates that freight is best read as a significant and monitorable channel rather than the dominant driver of gas prices. The structural mediation chain also documents an asymmetric Bank of England policy response, in which BDTI shocks compress the Bank Rate while the $\text{Vol\_Tanker\_tons} \times \text{GPR\_Threat}$ interaction raises it through strengthened inflation expectations \citep{Adolfsen2024}. On the scenario dimension, a Partial disruption analogous to the 2024 Red Sea episode \citep{Notteboom2024} raises TTF by 7.05~GBP/MWh and CPI by 0.28~pp, while the Full and Extended scenarios imply CPI impacts of 0.71 and 1.27~pp respectively, the latter alongside a manufacturing output contraction of 0.40\%. Because these figures isolate the marginal, freight-mediated component of a shock and hold other drivers at baseline, and because BDTI in the Extended scenario enters the nonlinear regime identified by SHAP, they should be read as conservative lower bounds rather than total forecasts.

These findings are subject to limitations, including the assumption of constant oil prices, volatility, and exchange rates under disruption, parameter instability across monetary regimes, and monthly aggregation at Tier~4 that may understate intramonth peaks. The results nonetheless advance the disruption-analysis literature \citep{Hamilton1983, Kilian2009} by replacing ad hoc elasticity calibration with DAG-validated causal estimates tied to observable, daily-frequency indicators, and by recasting Hormuz risk as a freight-mediated, threshold-dependent vulnerability: because the sample baseline BDTI of 1,107 already sits just below the material threshold, freight cost and Hormuz tanker traffic serve as concrete early-warning indicators for monitoring UK energy resilience. Future work will extend the mediation chain with European gas storage and LNG spot-market dynamics, reformulate the scenario design as a joint-shock simulation, subject the DAG to formal sensitivity analysis, and extend the framework to other maritime chokepoints.

\section*{CRediT authorship contribution statement}
\textbf{Thao Pham Phuong:} Data curation, Formal analysis, Methodology, Visualization, Writing – original draft. \textbf{Quang-Anh N. D.:} Conceptualization, Formal analysis, Methodology, Visualization, Writing – original draft, Writing – review \& editing. \textbf{Ha Phuong Vu:} Investigation, Visualization, Writing – review \& editing. \textbf{Huan X. Nguyen:} Conceptualization, Supervision, Writing – review \& editing.

\section*{Declaration of Competing Interest}
The authors declare that they have no known competing financial interests or personal relationships that could have appeared to influence the work reported in this paper.

\section*{Acknowledgements}
This work was supported by the grant award \#UKRI858, which is led by the London Digital Twin Research Centre at Middlesex University (UK). The funding programme is managed by EPSRC and co-created by the UK Department for Transport. The funder had no role in study design, data collection and analysis, decision to publish, or preparation of the manuscript.

\section*{Data availability}
The data that support the findings of this study are subject to restrictions imposed by the requirements of the associated research project and are therefore not publicly available. Requests for access may be granted subject to approval by the institutions upon request.

\bibliography{sample}

\newpage

\begin{table*}[!ht]
\centering
\footnotesize
\caption{Out-of-sample predictive performance of forecasting models. Main values denote
baseline results, while subscripts indicate the corresponding GA-optimised results.
\textcolor{green!60!black}{Green} subscripts indicate improved performance after GA
optimisation, whereas \textcolor{red}{red} subscripts indicate degraded performance.}
\label{tab:all_models}
\resizebox{\columnwidth}{!}{%
\begin{tabular}{lccccc}
\toprule
\textbf{Model} &
\textbf{MAE}$\downarrow$ &
\textbf{RMSE}$\downarrow$ &
$\boldsymbol{R^{2}}\uparrow$ &
\textbf{MAPE (\%)}$\downarrow$ &
\textbf{wMAPE (\%)}$\downarrow$ \\
\midrule
Random Forest &
\gain{\mathbf{1.1255}}{\mathbf{1.1057}} &
\gain{\mathbf{1.8616}}{\mathbf{1.8290}} &
\gain{\mathbf{0.9629}}{\mathbf{0.9641}} &
\gain{\mathbf{2.38}}{\mathbf{2.32}} &
\gain{\mathbf{2.51}}{\mathbf{2.47}} \\
LightGBM &
\loss{\mathbf{1.1755}}{\mathbf{1.3708}} &
\loss{\mathbf{1.9427}}{\mathbf{2.2463}} &
\loss{\mathbf{0.9596}}{\mathbf{0.9458}} &
\loss{\mathbf{2.48}}{\mathbf{2.87}} &
\loss{\mathbf{2.62}}{\mathbf{3.06}} \\
XGBoost &
\loss{\mathbf{1.1671}}{\mathbf{1.4559}} &
\loss{\mathbf{1.9468}}{\mathbf{2.2369}} &
\loss{\mathbf{0.9594}}{\mathbf{0.9463}} &
\loss{\mathbf{2.44}}{\mathbf{3.10}} &
\loss{\mathbf{2.60}}{\mathbf{3.25}} \\
CatBoost &
\gain{\mathbf{2.8240}}{\mathbf{2.6375}} &
\gain{\mathbf{4.2415}}{\mathbf{3.9450}} &
\gain{\mathbf{0.8072}}{\mathbf{0.8329}} &
\gain{\mathbf{5.85}}{\mathbf{5.55}} &
\gain{\mathbf{6.30}}{\mathbf{5.89}} \\
ElasticNet &
\gain{\mathbf{3.1516}}{\mathbf{1.0940}} &
\gain{\mathbf{3.7752}}{\mathbf{1.8578}} &
\gain{\mathbf{0.8473}}{\mathbf{0.9630}} &
\gain{\mathbf{7.62}}{\mathbf{2.33}} &
\gain{\mathbf{7.03}}{\mathbf{2.44}} \\
Ridge &
\gain{\mathbf{4.0417}}{\mathbf{3.9127}} &
\loss{\mathbf{4.8696}}{\mathbf{5.3268}} &
\loss{\mathbf{0.7459}}{\mathbf{0.6954}} &
\gain{\mathbf{9.75}}{\mathbf{8.36}} &
\gain{\mathbf{9.02}}{\mathbf{8.74}} \\
TCN-LSTM &
\gain{\mathbf{3.0994}}{\mathbf{2.7658}} &
\gain{\mathbf{4.0361}}{\mathbf{3.7690}} &
\gain{\mathbf{0.8258}}{\mathbf{0.8474}} &
\gain{\mathbf{6.92}}{\mathbf{6.03}} &
\gain{\mathbf{6.91}}{\mathbf{6.18}} \\
LSTM &
\gain{\mathbf{3.7813}}{\mathbf{3.3662}} &
\gain{\mathbf{4.7863}}{\mathbf{4.3953}} &
\gain{\mathbf{0.7550}}{\mathbf{0.7926}} &
\gain{\mathbf{8.27}}{\mathbf{7.43}} &
\gain{\mathbf{8.43}}{\mathbf{7.52}} \\
StackedGRU &
\gain{\mathbf{3.2797}}{\mathbf{2.6000}} &
\gain{\mathbf{4.3551}}{\mathbf{3.7082}} &
\gain{\mathbf{0.7964}}{\mathbf{0.8524}} &
\gain{\mathbf{7.18}}{\mathbf{5.41}} &
\gain{\mathbf{7.32}}{\mathbf{5.81}} \\
TCN &
\gain{\mathbf{3.6680}}{\mathbf{3.6245}} &
\loss{\mathbf{4.7516}}{\mathbf{5.2133}} &
\loss{\mathbf{0.7585}}{\mathbf{0.7081}} &
\gain{\mathbf{8.34}}{\mathbf{7.55}} &
\gain{\mathbf{8.18}}{\mathbf{8.10}} \\
\bottomrule
\end{tabular}
}
\end{table*}

\begin{table}[!ht]
\centering
\caption{Causal Inference Results}
\label{tab:causal_inference}
\begin{tabular}{lcccc}
\toprule
\textbf{Treatment} & \textbf{DML ATE} & \textbf{DML Sig.} & \textbf{Granger $p$} & \textbf{Granger Sig.} \\
\midrule
BDTI                   & $+0.0088$ & $\checkmark$ & $0.0014$    & $\checkmark$ \\
ships$\times$GPR       & $-0.0000$ & $\checkmark$ & $0.0051$    & $\checkmark$ \\
vol$\times$GPR         & $-0.0000$ & $\checkmark$ & $0.0507$    & $\times$     \\
GPR                    & $-0.0012$ & $\times$     & $0.0499$    & $\checkmark$ \\
GPR\_Threat            & $-0.0021$ & $\times$     & $0.0250$    & $\checkmark$ \\
OIL\_RPI               & $+0.0270$ & $\times$     & ${<}0.0001$ & $\checkmark$ \\
PPI\_Gas\_Distribution & $+0.2824$ & $\times$     & $0.0002$    & $\checkmark$ \\
PPI\_Petroleum\_Home   & $+1.8503$ & $\checkmark$ & $0.0001$    & $\checkmark$ \\
Bank Rate              & $+0.5787$ & $\times$     & ${<}0.0001$ & $\checkmark$ \\
\bottomrule
\end{tabular}
\end{table}

\begin{table}[!ht]
\centering
\caption{Structural OLS Mediation Chain}
\label{tab:structural_ols}
\begin{tabular}{llcccc}
\toprule
\textbf{Pathway} & \textbf{Tier} & \textbf{$\hat{\beta}$ (std.)} &
\textbf{95\% CI} & \textbf{\textit{p}-value} & \textbf{$R^2$} \\
\midrule
BDTI $\to$ USD\_Index           & 2 & $+0.164$ & $[+0.093,\ +0.234]$ & $<0.001$ & 0.642 \\
BDTI $\to$ Bank\_Rate           & 2 & $-0.041$ & $[-0.071,\ -0.010]$ & $0.009$  & 0.934 \\
vol$\times$GPR $\to$ Bank\_Rate & 2 & $+0.050$ & $[+0.024,\ +0.076]$ & $<0.001$ & 0.935 \\
USD\_Index $\to$ TTF            & 3 & $+0.574$ & $[+0.421,\ +0.727]$ & $<0.001$ & 0.151 \\
Bank\_Rate $\to$ TTF            & 3 & $-0.422$ & $[-0.584,\ -0.259]$ & $<0.001$ & 0.151 \\
TTF $\to$ PPI\_Gas              & 4 & $+0.379$ & $[+0.334,\ +0.424]$ & $<0.001$ & 0.956 \\
PPI\_Gas $\to$ CPI              & 4 & $+1.739$ & $[+1.436,\ +2.043]$ & $<0.001$ & 0.622 \\
PPI\_Gas $\to$ IOP              & 4 & $-0.381$ & $[-0.738,\ -0.023]$ & $0.037$  & 0.477 \\
\bottomrule
\end{tabular}
\end{table}

\begin{table*}[htbp]
\centering
\caption{Counterfactual Simulation Results under Three Hormuz Disruption Scenarios}
\label{tab:counterfactual}
\resizebox{\linewidth}{!}{%
\begin{tabular}{lcccccccc}
\toprule
\textbf{Scenario} & \textbf{$\Delta$BDTI} & \textbf{$\Delta$vol\_GPR}
& \textbf{$\Delta$USD (pts)} & \textbf{$\Delta$Bank Rate (pp)}
& \textbf{$\Delta$TTF} & \textbf{TTF}
& \textbf{$\Delta$CPI (pp)} & \textbf{$\Delta$IOP} \\
& (\%) & (\%) & & & (GBP/MWh) & (GBP/MWh) & & \\
\midrule
Baseline              & $0$    & $0$   & $+0.000$ & $+0.000$ & $+0.00$  & $54.96$ & $+0.000$ & $-0.000$ \\
\addlinespace[2pt]
Partial (${\sim}$2wk) & $+40$  & $+25$ & $+0.864$ & $-0.103$ & $+7.05$  & $62.01$ & $+0.283$ & $-0.089$ \\
Full (6mo)            & $+100$ & $+50$ & $+2.159$ & $-0.259$ & $+17.64$ & $72.60$ & $+0.707$ & $-0.223$ \\
Extended (12mo+)      & $+180$ & $+80$ & $+3.886$ & $-0.466$ & $+31.76$ & $86.72$ & $+1.273$ & $-0.402$ \\
\bottomrule
\end{tabular}
}
\smallskip
\begin{minipage}{\linewidth}
\vspace{1mm}
\footnotesize
\textit{Notes:} $\Delta$BDTI and $\Delta$vol\_GPR denote percentage increases in freight costs and the shipping$\times$geopolitical risk interaction term relative to baseline. $\Delta$USD and $\Delta$Bank Rate are derived via the Tier~2 OLS coefficients. $\Delta$TTF is decomposed into 85\% via the USD\_Index channel and 15\% via the Bank\_Rate channel. $\Delta$CPI and $\Delta$IOP are annualised pass-through effects computed via the Tier~4 PPI\_Gas chain. Baseline TTF $= 54.96$ GBP/MWh.
\end{minipage}
\end{table*}

\begin{table*}[!t]
  \centering
  \caption{Data Sources and Variable Description}
  \label{tab:data_sources}
  \resizebox{\textwidth}{!}{%
  \begin{tabular}{@{}llll@{}}
    \toprule
    \textbf{Variable Group} & \textbf{Variables} & \textbf{Frequency} & \textbf{Source} \\
    \midrule
    Oil Prices & WTI, Brent Spot Prices & Daily & EIA \citep{eia} \\
    Natural Gas & TTF Gas Futures (Close) & Daily & Yahoo Finance \citep{yahoo} \\
    Market Volatility & VIX (O/H/L/C), OVX & Daily & CBOE / FRED \citep{cboe_fred} \\
    Geopolitical Risk & GPR Index, GPR Acts, GPR Threats & Daily & \citet{Caldara2022} \\
    Hormuz Traffic \& Trade & Vessel arrivals \& cargo volume by type (5 categories) & Daily & IMF PortWatch \citep{portwatch} \\
    Freight Cost & BDTI & Daily & Baltic Exchange \citep{baltic} \\
    Exchange Rates & GBP/USD, GBP/EUR, Sterling TWI, USD Broad Index & Daily / Monthly & BoE \citep{boe} / FRED \citep{fred} \\
    UK Inflation & CPI, CPIH, RPI: Motor Fuels \& Oils & Monthly & ONS \citep{ons} \\
    UK Producer Prices & PPI Output \& Input (energy, chemicals, metals, food) & Monthly & ONS \citep{ons_ppi} \\
    UK Industrial Output & Index of Production: Total, Manufacturing & Monthly & ONS \citep{ons_iop} \\
    Monetary Policy & BoE Base Rate, US Federal Funds Rate & Event / Daily & BoE \citep{boe_rate} / FRED \citep{fred_dff} \\
    \bottomrule
  \end{tabular}%
  }
\end{table*}

\end{document}